\def\FuseSpecNVIDIA{}
\PassOptionsToPackage{table}{xcolor}
\makeatletter
\IfFileExists{zlmtt.sty}{}{%
  \@namedef{ver@zlmtt.sty}{}%
  \@namedef{opt@zlmtt.sty}{scaled=1.0}%
}
\makeatother
\documentclass[10pt, logo, twocolumn, copyright]{nvidiatechreport}
\usepackage{microtype}

\usepackage{amsmath,amsfonts,bm}

\def\eqref#1{equation~\ref{#1}}

\def\1{\bm{1}}

\DeclareMathAlphabet{\mathsfit}{\encodingdefault}{\sfdefault}{m}{sl}
\SetMathAlphabet{\mathsfit}{bold}{\encodingdefault}{\sfdefault}{bx}{n}

\usepackage{hyperref}
\usepackage{bookmark}
\usepackage{xr}
\usepackage{url}

\usepackage{placeins}
\usepackage{booktabs}
\usepackage{multirow}
\usepackage{xcolor}
\usepackage{graphicx}
\usepackage{caption}
\usepackage{amsmath,amssymb}
\usepackage{algorithm}
\usepackage{amsthm}
\usepackage{subcaption}
\usepackage{adjustbox}

\usepackage{tikz}
\usepackage{wrapfig}
\usetikzlibrary{decorations.pathreplacing}

\definecolor{cacheblue}{HTML}{9ECAE1}
\definecolor{verifyorange}{HTML}{FDCB8C}
\definecolor{prefixpurple}{HTML}{C7B9E2}
\definecolor{branchgreen}{HTML}{A8DDB5}
\definecolor{maskgray}{HTML}{E8E8E8}

\usepackage{array}

\definecolor{nldgreen}{HTML}{E8F3E7}
\newcolumntype{G}{>{\columncolor{nldgreen}\centering\arraybackslash}p{3.0cm}}

\definecolor{categorygray}{HTML}{F0F0F0}
\definecolor{averagegray}{HTML}{E8E8E8}
\definecolor{avggray}{HTML}{EEEEEE}

\definecolor{nldgreen}{HTML}{E8F3E7}

\newcommand{\methodname}{FuseSpec}

\ifdefined\FuseSpecNVIDIA
  \usepackage[numbers]{natbib}
  \usepackage{algorithmic}
  \usepackage{changepage} 
\else
  \usepackage{mlsys2025} 
\fi

\newcommand{\Require}{\REQUIRE}
\newcommand{\State}{\STATE}
\newcommand{\Statex}{\item[]}
\newcommand{\While}[1]{\WHILE{#1}}
\newcommand{\EndWhile}{\ENDWHILE}

\newcommand{\Comment}[1]{%
  \hfill{\color{blue!70!black}\COMMENT{#1}}%
}

\newcommand{\Call}[2]{%
  \ensuremath{\operatorname{#1}\!\left(#2\right)}}
\newcommand{\Return}{\textbf{return}\ }
\newcommand{\Function}[2]{%
  \Statex \textbf{function} \textsc{#1}(#2)%
  \begin{ALC@g}%
}
\newcommand{\EndFunction}{%
  \end{ALC@g}%
  \Statex \textbf{end function}%
}

\newcommand{\FuseSpecTitle}{\methodname{}: Draft and Verify in Parallel with a Unified
Model for Efficient Self-Speculative Decoding}

\newcommand{\FuseSpecAbstract}{%

Standard speculative decoding methods typically rely on lightweight auxiliary drafters whose limited capacity can constrain proposal quality. We introduce FuseSpec, a speculative decoding framework that uses the target model itself to verify the current proposal and draft next-round proposals in a single forward pass. Our framework equips the frozen target model with a LoRA adapter
that enables parallel token drafting. Our key insight is that features already produced during drafting, such as draft confidence, can predict likely acceptance lengths, enabling provisional next-round drafting to proceed in parallel with exact verification. A lightweight micro-verifier estimates token-level acceptance
probabilities from these features, guiding prefix selection for
\emph{selective next-round drafting} within the same forward pass
as exact verification. Exact target verification determines which tokens are committed, preserving the target distribution. Across 8B to 27B target models on SPEED-Bench, \methodname{} delivers 39--61\% faster decoding on average than DSpark, with 58--98\% faster decoding at 16K context, while using 34--64\% fewer additional parameters. We provide the code, along with the model weights and blog post on the project page: \url{https://nvlabs.github.io/FuseSpec/}
}

\newcommand{\teaserfigure}{%
  \begingroup
  \captionsetup{type=figure}%
  \centering
  \includegraphics[width=\linewidth]{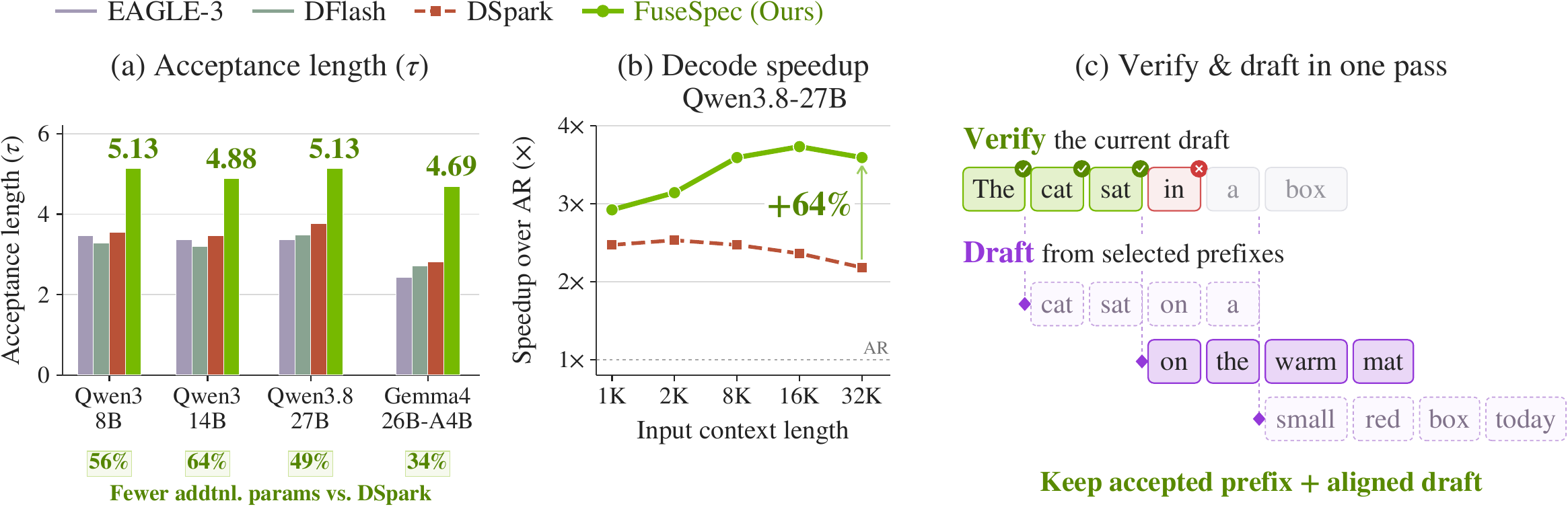}%
  \captionof{figure}{%
\textbf{FuseSpec overview.} \emph{Left:} FuseSpec achieves 25--47\% higher acceptance lengths per target-model forward than prior drafters on SPEED-Bench across 8B--27B target models in BF16 with greedy decoding while using $\geq 34\%$ fewer additional parameters than DSpark.
\emph{Middle:} FuseSpec achieves up to 64\% faster decoding than prior drafters on a single GB200 GPU using FP8 with concurrency 1 on SPEED-Bench across input context lengths
on Qwen3.8-27B.
\emph{Right:} \methodname{} verifies the current proposal and
prepares next-round drafts from selected prefixes in one shared
forward pass, retaining the accepted prefix and its aligned draft.
}%
\label{fig:teaser}%
\par
\endgroup
}

\ifdefined\FuseSpecNVIDIA
\title{\FuseSpecTitle}

\author{%
Marianne Arriola$^{*\dagger1}$,
Yonggan Fu$^{*}$,
Nicolai Oswald$^{*}$,
Jindong Jiang,
Nima Fathi,
Shih-Yang Liu,
Qi Cheng,
Ali Taghibakhshi,
Rui Pan,
Xin Li,
Volodymyr Kuleshov${^1}$,
Pavlo Molchanov
}

\correspondingauthor{%
$^{*}$Equal contribution; Yonggan Fu as project lead. This work was done during Marianne Arriola's internship at NVIDIA.
$^{\dagger}$Marianne Arriola and Volodymyr Kuleshov are affiliated with Cornell Tech.
}

\begin{abstract}
\FuseSpecAbstract
\end{abstract}

\makeatletter
\renewcommand{\maketitle}{%
  \twocolumn[%
    \begin{adjustwidth}{0pt}{24pt}%
      \begin{flushleft}%
        {\raggedright \titlefont \@title\par}%
        \vskip11pt%
        {\raggedright \@author\par}%
        \vskip20pt%
      \end{flushleft}%
    \end{adjustwidth}%
    \abscontent
    \vskip16pt%
    \teaserfigure
    \vskip20pt%
  ]%
  \thispagestyle{firststyle}%
}
\makeatother

\else
\mlsystitlerunning{\FuseSpecTitle}
\fi

\begin{document}
\ifdefined\FuseSpecNVIDIA
  \maketitle
\else
\twocolumn[
\mlsystitle{\FuseSpecTitle}

\begin{mlsysauthorlist}
\mlsysauthor{Anonymous Authors}{anon}
\end{mlsysauthorlist}
\mlsysaffiliation{anon}{Anonymous Institution}
\mlsyscorrespondingauthor{Anonymous Author}{anon.email@domain.com}

\vskip 0.3in
\begin{abstract}
\FuseSpecAbstract
\end{abstract}

{
\begin{minipage}{\textwidth}
\teaserfigure
\end{minipage}
\par\vspace{2\baselineskip}
}
]
\printAffiliationsAndNotice{}
\fi

\providecommand{\fuseTPSspeed}[2]{%
  \shortstack{#1\\{#2$\times$}}%
}
\providecommand{\fuseTPSplaceholder}{\fuseTPSspeed{--}{--}}
\providecommand{\fuseTPSbenchmark}{\multirow{2}{*}{\fuseTPSplaceholder}}

\section{Introduction}

Standard autoregressive decoding in large language models (LLMs) requires a target-model forward pass for each generated token. Speculative decoding accelerates generation by
drafting multiple candidate tokens at low cost, verifying them in parallel using the target
model, and applying an acceptance rule that preserves the target distribution
\citep{chen2023accelerating,leviathan2023fast}. Decoding efficiency therefore
depends on the latency of each decoding round and the number of output tokens accepted in that round.

Most existing speculative decoding methods reduce drafting cost using lightweight
auxiliary drafters, including prediction heads~\citep{cai2024medusa,li2024eagle,li2024eagle2,li2026eagle3,cai2025fastmtp,ankner2024hydra,cheng2024recurrent} or separate parallel draft models~\citep{an2026pard,an2026pard2,chen2026dflash,cheng2026dspark}.
Although efficient, these drafters have lower capacity than the target
model, which can limit proposal quality and the achievable acceptance
length. Long-context inference poses an additional generalization challenge: prior work reports reduced draft acceptance for DFlash~\citep{chen2026dflash} and EAGLE-3~\citep{li2026eagle3, abramovich2026speed} at context lengths beyond those used for drafter training.

\begin{figure*}[ht!]
    \centering
    \includegraphics[width=0.91\textwidth]{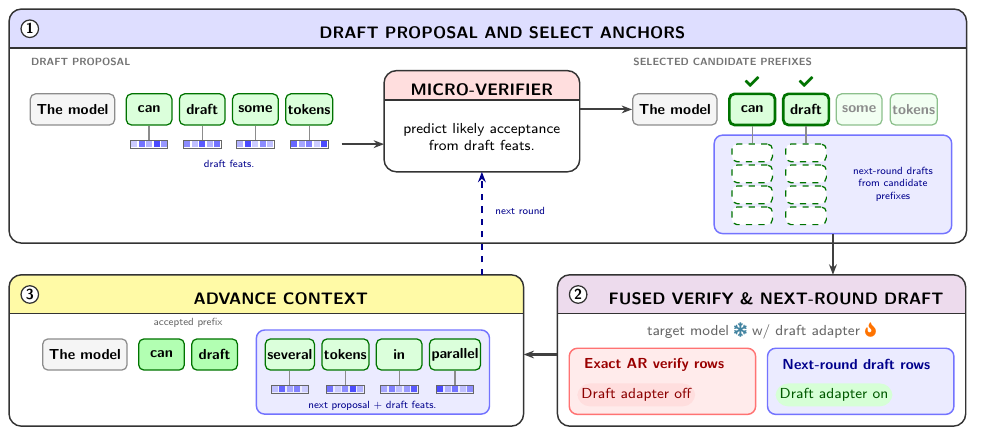}

    \caption{\textbf{Overview of \methodname{} inference.}
(1) A lightweight micro-verifier reuses draft features to predict provisional acceptance lengths
for next-round drafting.
(2) The shared backbone verifies the current proposal while simultaneously
drafting continuations from the provisionally accepted prefixes. The draft adapter is
disabled on verification rows and enabled on drafting rows.
(3) Exact verification advances the committed context; the draft rooted at
the longest compatible prefix and its features are reused for the
next round.}
    \label{fig:graphical-abstract}
    \vspace{-1em}
\end{figure*}

In light of these limitations, we advocate a different direction: \emph{turning the
target model into its own drafter}. 
Using the target model for drafting offers two benefits: (1) it can produce higher-quality proposals with longer acceptance lengths, including at context lengths beyond those used for drafter training; and (2) it enables verification and next-round drafting in a single forward pass through the shared backbone~\citep{liu2026tidar}.

Realizing this opportunity efficiently, however, remains challenging. Existing self-speculative methods either invoke the shared backbone sequentially for drafting and verification, requiring two full-model passes per decoding round~\citep{fu2026nemotronlabsdiffusion}, or fuse verification with next-round drafting for every possible accepted prefix~\citep{liu2026tidar}. For proposal length $B$, exhaustive prefix coverage requires
$O(B^2)$ drafting positions, increasing compute and activation
memory even though only one successor draft is retained after
verification. The key challenge is to combine exact verification and high-quality next-round drafting in a single forward pass while limiting wasted computation.

We introduce \textbf{\methodname{}}, a speculative decoding framework
that verifies the current proposal and drafts next-round proposals
in a single forward pass. We equip the frozen target
model with a lightweight LoRA adapter~\citep{hu2021lora} that enables parallel drafting while preserving the original causal target computation for exact verification. Our \emph{fused selective next-round drafting} prepares continuations from
a small set of likely accepted prefixes in the same forward pass
that verifies the current proposal. Our key insight is that the features already produced during drafting, such as draft confidence,
are also predictive of how much of the proposal the target will accept.
A lightweight \emph{micro-verifier} reuses
these features to estimate token-level acceptance probabilities and guide prefix selection, allowing the selected next-round draft blocks to be processed in parallel with verification. 

We jointly execute verification and next-round drafting using a structured mask in the target model's attention layers. Verification positions retain causal attention with the adapter disabled, while adapter-enabled drafting positions generate continuations from the selected prefixes. Preparing length-$B$ drafts from $M$ selected prefixes requires $O(MB)$ provisional drafting positions, compared with $O(B^2)$ for exhaustive prefix coverage~\citep{liu2026tidar}. Prefix selection determines which next-round proposals are precomputed, while exact target verification commits tokens.

Our contributions are summarized as follows:
\begin{enumerate}
    
    \item We introduce \textbf{\methodname{}}, a speculative decoding framework that uses a shared high-capacity
    target backbone for parallel drafting and exact verification in one forward pass. 
    A lightweight adapter enables high-quality drafting while keeping the pretrained backbone frozen. \methodname{} uses at least 13\% fewer additional parameters than corresponding DFlash and DSpark drafters.
    \newline

    \item We propose \emph{fused selective next-round drafting},
    which prepares next-round proposals from a small set of likely
    accepted prefixes in the same target-model forward pass that
    verifies the current proposal. A lightweight micro-verifier
    reuses drafting features to estimate token-level acceptance and guide prefix selection.\newline

    \item We demonstrate gains in decoding progress across domains
and context lengths.  On the throughput split of SPEED-Bench, \methodname{} increases mean accepted tokens per target-model forward pass by 25--47\% over the strongest evaluated baseline for each target. Further, using FP8 on a single GB200 GPU, \methodname{}'s mean decoding throughput is 39--61\% higher than DSpark's across input lengths and entropy levels.

\end{enumerate}

\section{Background}

\paragraph{Notation.}
Each token is a $V$-dimensional one-hot column vector, and
$\mathbf{z}^{1:L} = (\mathbf{z}^1,\ldots,\mathbf{z}^L)$ denotes
a sequence of $L$ tokens. The $V$-th category is reserved for
\texttt{[MASK]}, with one-hot vector $\mathbf{m}$.
For sequences $\mathbf{a}$ and $\mathbf{b}$,
$\mathbf{a}\circ\mathbf{b}$ denotes concatenation.

\subsection{Speculative Decoding with Parallel Drafts}
Speculative decoding uses a drafter to propose tokens and an
autoregressive (AR) target model to verify them
\citep{leviathan2023fast,chen2023accelerating}. 
We consider drafters that generate multiple future tokens from a single drafter forward pass~\citep{gloeckle2024better,chen2026dflash,cheng2026dspark}.
For prefix $\mathbf{c}:=\mathbf{c}^{1:L}$ and $B$
proposal tokens $\mathbf{x}^{1:B}$, the target distribution factorizes as
\begin{equation}
    p_\theta(\mathbf{x}^{1:B}\mid\mathbf{c})
    =
    \prod_{i=1}^{B}
    p_\theta\!\left(
        \mathbf{x}^i\mid\mathbf{c},\mathbf{x}^{<i}
    \right).
    \label{eq:ar_factorization}
\end{equation}
When tokens are sampled independently
conditional on $\mathbf{c}$, the joint proposal factorizes as
\begin{equation}
    q(\mathbf{x}^{1:B}\mid\mathbf{c})
    =
    \prod_{i=1}^{B}q(\mathbf{x}^i\mid\mathbf{c}).
    \label{eq:mtp_marginals}
\end{equation}
Given acceptance of all earlier tokens,
$\mathbf{x}^i$ is accepted with probability
$a(\mathbf{x}^i)
    =
    \min\left(
        1,\,
        \frac{
            p_\theta(\mathbf{x}^i\mid\mathbf{c},\mathbf{x}^{<i})
        }{
            q(\mathbf{x}^i\mid\mathbf{c})
        }
    \right)$.

\subsection{Speculative Decoding with a Unified Backbone}
\label{subsec:speculative-decoding-with-a-unified-backbone}

Drafting and verification can share a pretrained backbone through
joint training \citep{fu2026nemotronlabsdiffusion,liu2026tidar}
or a LoRA drafting adapter on a frozen target model
\citep{samragh2025solospec,hu2021lora}. Using the full backbone for
drafting can improve proposal quality and acceptance length. When drafting and verification execute sequentially, however, each decoding round requires two full backbone forward passes, limiting throughput.

Quadratic decoding~\citep{liu2026tidar,samragh2025solospec} combines exact
verification with next-round drafting in a single forward pass. For a proposal of length $B$, exhaustive prefix coverage prepares a length-$B$ successor draft conditioned on $\mathbf{c}\circ\mathbf{x}^{1:k}$ for every possible accepted-prefix
length $k\in\{0,\ldots,B\}$. This requires $O(B^2)$ drafting positions, increasing compute and
activation memory even though only one successor draft is
retained after verification. This overhead motivates selective next-round drafting from likely accepted prefixes.

\paragraph{Row-Gated LoRA Drafting.}
A shared backbone supports two computation modes: causal next-token prediction (NTP) for exact verification and parallel multi-token prediction (MTP) for drafting~\citep{fu2026nemotronlabsdiffusion, samragh2025solospec}. Row-gated LoRA enables these modes by applying trainable updates only to drafting rows while keeping the pretrained backbone frozen.

Let $F_\theta$ denote a pretrained AR backbone with frozen
parameters $\theta$. Selected linear layers
are augmented with trainable low-rank updates \citep{hu2021lora} parameterized by
$\theta_\Delta$. For a pretrained linear transformation
\(W_\theta^{(\ell)}\) at layer \(\ell\), let $\Delta W_{\theta_\Delta}^{(\ell)}
=
\frac{\alpha}{r}
B_{\theta_\Delta}^{(\ell)}
A_{\theta_\Delta}^{(\ell)}$ where
\(A_{\theta_\Delta}^{(\ell)}
\in\mathbb{R}^{r\times d_{\mathrm{in}}}\),
\(B_{\theta_\Delta}^{(\ell)}
\in\mathbb{R}^{d_{\mathrm{out}}\times r}\),
\(r\) is the LoRA rank, and \(\alpha\) is a scaling factor.
For row \(t\), the adapted transformation is
\begin{equation}
y^{(\ell,t)}
=
W_\theta^{(\ell)}x^{(\ell,t)}
+
h^t
\Delta W_{\theta_\Delta}^{(\ell)}
x^{(\ell,t)},
\label{eq:gated_lora}
\end{equation}
with the deterministic gate
\begin{equation}
h^t
=
\begin{cases}
0, & \text{NTP target-verification row},\\
1, & \text{MTP drafting row}.
\end{cases}
\label{eq:lora_gate}
\end{equation}

For target-verification rows, $h^t=0$, so the adapter contribution
vanishes. For drafting rows, $h^t=1$, enabling the LoRA
update. A structured attention mask separately enforces causal
attention for verification and blockwise attention for parallel MTP.

\section{\methodname{}: Draft and Verify in a Single Forward Pass}
\label{sec:method}

We introduce \methodname{}, a speculative decoding framework  that verifies the current proposal
while preparing candidate next-round drafts in a single forward pass through the shared target backbone, as shown in Figure~\ref{fig:graphical-abstract}. A lightweight micro-verifier reuses drafting features to estimate token-level acceptance probabilities and guide provisional prefix selection. Exact target verification determines which tokens are committed.

We describe (i) an \textbf{inference algorithm} for joint verification and next-round drafting; (ii) an \textbf{architecture} comprising a row-gated LoRA drafting adapter, a lightweight micro-verifier, and a bigram correction head that adjusts draft logits; and (iii) a \textbf{training algorithm} that jointly optimizes these trainable components while keeping the pretrained backbone frozen.

\begin{algorithm}[t]
\caption{\methodname{} inference}
\label{alg:dunify_inference}
\begin{algorithmic}[1]
\raggedright
\Require Frozen backbone $F_\theta$, draft adapter $\theta_\Delta$,
bigram correction head $b_\psi$, provisional acceptance policy $\pi_\phi$, draft length $B$, prefix $\mathbf c$

\State $p, \{q,\mathbf h\} \gets
       F_{\theta,\theta_\Delta}
       (\mathbf m^{1:B} \mid \mathbf c)$ \Comment{first draft}
       
\State $\mathbf x^1\sim p$ \Comment{target first token}
\State $\mathbf x, q\gets
       \operatorname{Sample}_\psi(q,\mathbf h;\mathbf x^1)$ \Comment{sampled draft}
\While{$\mathbf c$ is unfinished}
    \State $\hat k_1,\ldots,\hat k_M\gets
           \pi_\phi(\mathbf h,\mathbf x)$ \Comment{predicted accept len.}
    \State $\mathbf x_{\mathrm{input}}\gets
       [\mathbf x
       \circ\mathbf m_{\hat k_1}^{1:B}
       \circ\cdots\circ\mathbf m_{\hat k_M}^{1:B}]$ \Comment{fused input}
    \State $p,\{q_{\hat k_i},\mathbf h_{\hat k_i}\}_{i=1}^{M}
               \gets F_{\theta,\theta_\Delta}
               (\mathbf x_{\mathrm{input}}|\mathbf c)$ \Comment{fused pass}
    \State $k^\star \gets
       \Call{Verify}{\mathbf x^{1:\hat k_M},p,q}$ \Comment{exact acceptance}
    
    \State $\mathbf c\gets\mathbf c\circ\mathbf x^{1:k^\star}$ \Comment{advance w/ verified prefix}

   \State $k \gets \max \{ \hat{k}_i: \hat{k}_i \leq k^\star \}_{i=1}^M$ \Comment{next prefix}
\State $q,\mathbf h\gets
       q_k^{k^\star+1:k+B},
       \mathbf h_k^{k^\star+1:k+B}$
       \Comment{continuation}
\State $\mathbf x^1\sim p$ \Comment{target first token}
\State $\mathbf x, q\gets
       \operatorname{Sample}_\psi(q,\mathbf h;\mathbf x^1)$ \Comment{sampled draft}

\EndWhile
\State \Return $\mathbf c$
\end{algorithmic}
\end{algorithm}

\subsection{Inference Algorithm}
\label{sec:method_inference}

\methodname{} overlaps exact verification of the current
proposal with next-round drafting in a single target backbone pass
(Alg.~\ref{alg:dunify_inference}). Given prefix $\mathbf{c}$ and
proposal $\mathbf{x}^{1:B}$, a provisional acceptance policy $\pi$
predicts candidate accepted-prefix lengths using features already available from drafting, such as draft confidence, before exact target verification.
The target backbone, equipped with a row-gated LoRA adapter, performs two tasks in a single forward pass: (i) verifies the proposal with the adapter disabled and (ii) drafts subsequent proposals conditioned on provisionally accepted prefixes with the adapter enabled. After verification, decoding reuses the draft prepared from the longest
predicted prefix within the verified prefix.

\definecolor{catshade}{gray}{0.92}
\newcolumntype{g}{>{\columncolor{catshade}}c}

\subsubsection{Fused Verification and Next-Round Drafting}
Running verification and drafting simultaneously exploits the memory-bound regime of
sequential decoding, in which processing a modest number of extra
token positions can incur little additional latency
\citep{liu2026tidar,kuleshov2026build}. This allows us to prepare candidate
continuations alongside exact verification, before the accepted-prefix
length is known. 

Let $\mathbf h^{1:B}$ denote the drafting features for the current proposal $\mathbf x^{1:B}$, where
$\mathbf h^i\in\mathbb R^{d_h}$ and $d_h$ is the feature dimension. A provisional acceptance policy
$\pi$ predicts $M$ candidate accepted-prefix lengths:
\begin{equation}
    (\hat k_1,\ldots,\hat k_M)
    = \pi(\mathbf h^{1:B},\mathbf x^{1:B}),
\label{eq:accept_policy}
\end{equation}
\noindent where $1\le \hat k_1<\cdots<\hat k_M\le B$, with one next-round draft prepared from each predicted prefix. We describe example policy instantiations in Suppl.~\ref{suppl:anchor_selection_policies}.

Each predicted length $\hat{k}_i$ defines a candidate accepted
prefix $\mathbf{c}\circ\mathbf{x}^{1:\hat{k}_i}$. Logical token positions are indexed relative to the end of $\mathbf c$. We prepare a next-round draft from a candidate prefix using a block
of $B$ future-query tokens:
\begin{equation}
\mathbf{m}_{\hat{k}_i}^{1:B}
:=
\bigl(
\mathbf{m}^{\hat{k}_i+1},
\ldots,
\mathbf{m}^{\hat{k}_i+B}
\bigr).
\end{equation}
We pack the current proposal and next-round query blocks into
the input sequence for the fused pass:
\begin{equation}
    \mathbf{x}_{\mathrm{input}}
    =
    \left[
        \underbrace{
            \mathbf{x}^{1:B}
        }_{\text{verification}}
        \circ
        \underbrace{
            \mathbf{m}_{\hat{k}_1}^{1:B}
        }_{\text{draft from }\hat{k}_1}
        \circ
        \cdots
        \circ
        \underbrace{
            \mathbf{m}_{\hat{k}_M}^{1:B}
        }_{\text{draft from }\hat{k}_M}
    \right].
    \label{eq:fused_input}
\end{equation}
We visualize an example construction in Fig.~\ref{fig:graphical-abstract}.

We use a structured attention mask $\mathcal M$
(Suppl.~\ref{suppl:mask}) to control information flow within the
packed input \citep{arriola2025block}. Verification rows retain causal attention and cannot
attend to drafting rows. Each next-round drafting branch attends
only to the cached prefix, its selected proposal prefix
$\mathbf{x}^{1:\hat{k}_i}$, and its own future-query rows.
Attention among these query rows is bidirectional, and different
drafting branches are isolated. The drafting adapter is enabled
only on next-round drafting rows, preserving the target model's
standard AR computation on verification rows.

Let $p(\mathbf x^i\mid\mathbf x^{<i})$ denote the target
probability for proposal token $\mathbf x^i$, with
conditioning on the cached prefix $\mathbf c$ left implicit. For each selected length $\hat{k}_i$, let $q_{\hat{k}_i}$ and
$\mathbf{h}_{\hat{k}_i}$ denote per-position draft distributions
and features for positions $\hat{k}_i+1,\ldots,\hat{k}_i+B$,
conditioned on the provisional prefix
$\mathbf{c}\circ\mathbf{x}^{1:\hat{k}_i}$. A fused pass computes both the verification outputs for the
current proposal and the draft outputs for all $M$ parallel drafts:
\begin{equation}
\begin{aligned}
&\underbrace{
    \{p(\mathbf{x}^i|\mathbf{x}^{<i})\}_{i=1}^B
}_{\text{exact verification}},
\quad
\underbrace{
    \{q_{\hat{k}_i},\mathbf{h}_{\hat{k}_i}\}_{i=1}^M
}_{\text{next-round drafts}}  \gets
F_{\theta,\theta_\Delta}\bigl(
    \mathbf{x}_{\mathrm{input}};\mathcal M
\bigr).
\end{aligned}
\label{eq:fused_forward}
\end{equation}

For clarity, we keep KV-cache management implicit.

\begin{figure}[t]
\centering
\resizebox{\columnwidth}{!}{%
\begin{tikzpicture}[
    x=0.55cm,
    y=0.55cm,
    every node/.style={font=\scriptsize}
]

%

\fill[white] (0,0) rectangle (10,-9);

\fill[cacheblue] (0,0) rectangle (1,-9);

\fill[verifyorange] (1, 0) rectangle (2,-1);

\fill[verifyorange] (1,-1) rectangle (2,-2);
\fill[verifyorange] (2,-1) rectangle (3,-2);

\fill[verifyorange] (1,-2) rectangle (2,-3);
\fill[verifyorange] (2,-2) rectangle (3,-3);
\fill[verifyorange] (3,-2) rectangle (4,-3);

\fill[branchgreen] (1,-3) rectangle (2,-6);

\fill[branchgreen] (1,-6) rectangle (4,-9);

\fill[branchgreen] (4,-3) rectangle (7,-6);
\fill[branchgreen] (7,-6) rectangle (10,-9);

\foreach \x in {0,...,10} {
    \draw[white,line width=0.25pt]
        (\x,0) -- (\x,-9);
}
\foreach \y in {0,...,9} {
    \draw[white,line width=0.25pt]
        (0,-\y) -- (10,-\y);
}

\draw[black,line width=0.8pt] (0,0) rectangle (10,-9);

\foreach \x in {1,4,7} {
    \draw[black!65,line width=0.7pt]
        (\x,0) -- (\x,-9);
}
\foreach \y in {3,6} {
    \draw[black!65,line width=0.7pt]
        (0,-\y) -- (10,-\y);
}

\draw[black!65,line width=0.5pt,
      decorate,decoration={brace,amplitude=3pt,raise=1pt}]
    (0.1,0.50) -- (0.9,0.50)
    node[midway,above=0pt,font=\scriptsize\bfseries] {Cache};

\foreach \ya/\yb/\glabel in {%
    0/3/{Verify $p (\mathbf{x}^i | \cdot)$},
    3/6/{\shortstack{Next Draft \\ $q(\cdot | \mathbf{x}^{\leq \hat{k}_1})$}},
    6/9/{\shortstack{Next Draft \\ $q(\cdot | \mathbf{x}^{ \leq \hat{k}_2})$}}%
} {
    \pgfmathsetmacro{\ytop}{-\ya-0.2}
    \pgfmathsetmacro{\ybot}{-\yb+0.2}
    \draw[black!65,line width=0.5pt,
          decorate,decoration={brace,amplitude=3pt,raise=1pt}]
        (-0.95,\ybot) -- (-0.95,\ytop)
        node[midway,left=0pt,font=\scriptsize\bfseries] {\glabel};
}

\node at (0.5,0.35) {\(\mathbf{c}\)};

\foreach \j in {1,2,3} {
    \pgfmathsetmacro{\xpos}{\j+0.5}
    \node at (\xpos,0.35) {\(\mathbf{x}^{\j}\)};
}

\foreach \k/\xstart in {1/4,3/7} {
    \foreach \j in {1,2,3} {
        \pgfmathsetmacro{\xpos}{\xstart+\j-0.5}
        \pgfmathtruncatemacro{\dindex}{\k+\j}
        \node at (\xpos,0.35) {\(\mathbf{m}^{\dindex}\)};
    }
}

\foreach \i in {1,2,3} {
    \pgfmathsetmacro{\ypos}{-\i+0.5}
    \node[left] at (0,\ypos) {\(\mathbf{x}^{\i}\)};
}

\foreach \k/\base in {1/3,3/6} {
    \foreach \i in {1,2,3} {
        \pgfmathsetmacro{\ypos}{-\base-\i+0.5}
        \pgfmathtruncatemacro{\dindex}{\k+\i}
        \node[left] at (0,\ypos) {\(\mathbf{m}^{\dindex}\)};
    }
}

\end{tikzpicture}%
}
\caption{
Attention mask for proposal length $B=3$ and selected prefix
lengths $\hat{k}_1=1$ and $\hat{k}_2=3$.
Verification rows $\mathbf{x}^{1:3}$ retain causal attention.
Each next-round drafting branch attends only to the cached
prefix $\mathbf{c}$, its selected proposal prefix
$\mathbf{x}^{1:\hat{k}_i}$, and all query rows within its own branch.
}
\label{fig:fused-attention-mask-b3}

\end{figure}
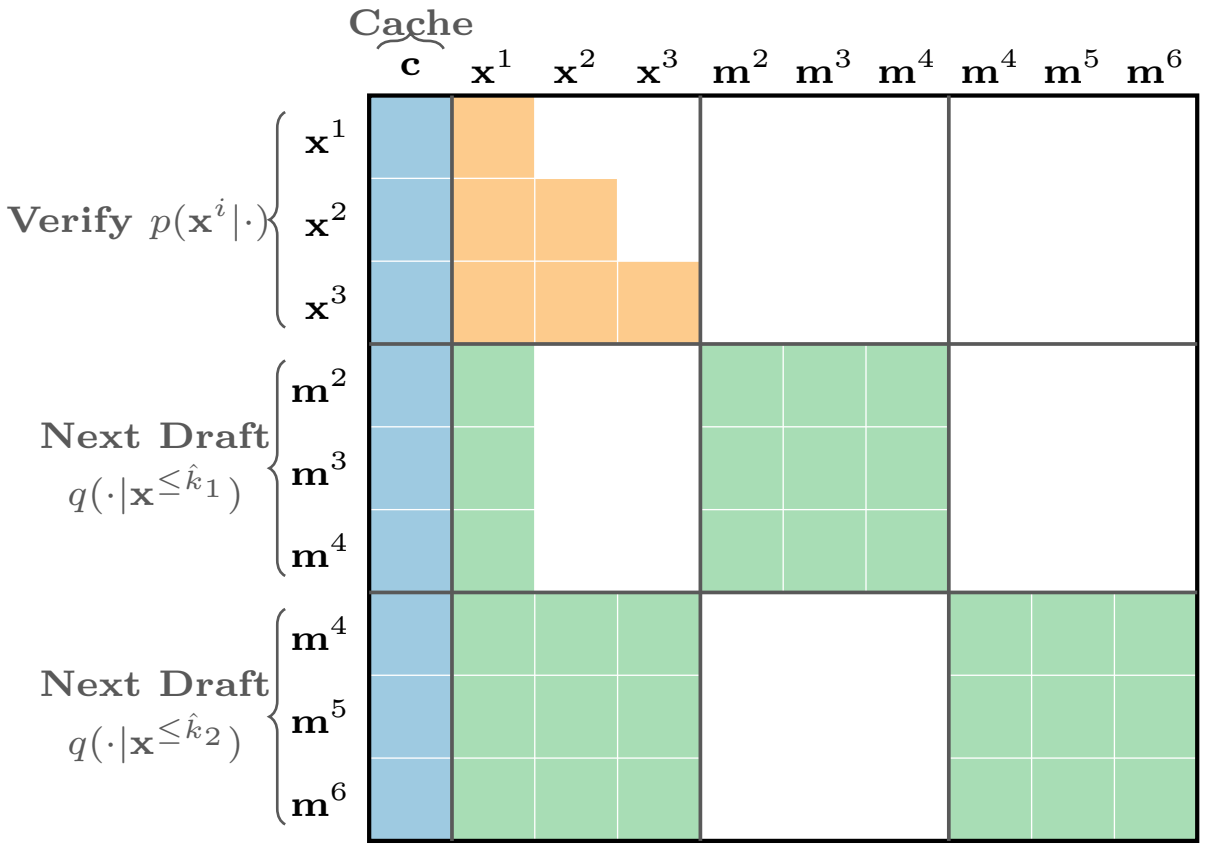

\paragraph{Progress Guarantee.}
After the fused pass, exact verification determines the
accepted-prefix length $k^\star$. Candidate proposal branches rooted at
$\hat{k}>k^\star$ depend on proposal tokens outside the accepted prefix and are discarded. Decoding prioritizes the longest aligned continuation rooted at $k^\dagger := \max\{\hat{k}_i:1\le i\le M,\ \hat{k}_i\le k^\star\}$. Continuation selection and recovery follow the rules in
Suppl.~\ref{suppl:anchor_selection_policies}. Decoding commits
at least one authoritative target token, ensuring progress in every verification round~\citep{leviathan2023fast}.

\subsubsection{Adaptive Parallel Draft Budget}
\label{sec:anchor_selection}

\begin{figure}[ht!]
\centering
\includegraphics[width=\columnwidth]{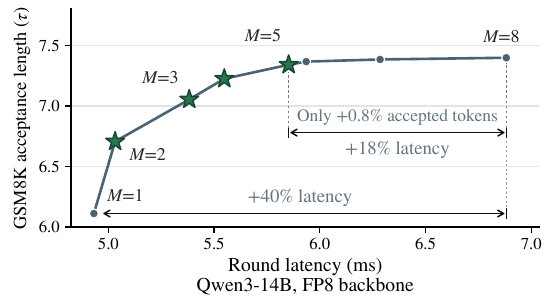}
\caption{\textbf{Latency--acceptance trade-off versus parallel draft
count $M$ for Qwen3-14B FP8.}
We plot GSM8K acceptance per target forward $\tau$ for 500 prompts
against profiled decoding-round latency.
Points correspond to $M=1,\ldots,8$ parallel drafts;
green stars highlight preferred configurations.}
\label{fig:ablation-parallel-drafts}
\end{figure}

Each fused decoding round prepares next-round drafts from provisionally accepted prefixes. Preparing more drafts covers additional verification outcomes but increases the cost of the fused forward pass (Fig. \ref{fig:ablation-parallel-drafts}). Our goal is to design a provisional acceptance policy $\pi$ that jointly chooses the number of parallel drafts and the positions to prepare them from using acceptance estimates and online latency measurements.

For a policy $\pi$, let
$\widehat{\mathcal K}_\pi \subseteq\{1, \ldots, B\}$ denote its selected prefix
lengths. We evaluate a policy $\pi$ by estimating expected decoding progress $\mathbb E_\pi[k^\star]$ and prediction confidence $\Pr_\pi(k^\star\in\widehat{\mathcal K}_\pi)$ (see derivations in
Suppl.~\ref{suppl:anchor_selection_policies}), as well as latency overhead from $|\widehat{\mathcal K}_\pi |$ parallel drafts.
At round $t$, we select a provisional acceptance policy $\widehat\pi_t$ balancing these quantities:
\begin{equation}
\widehat\pi_t\in\arg\max_{\pi}
\Bigl[
\underbrace{\mathbb{E}_{\pi}[k^\star]}_{\text{progress}}
+\underbrace{
\Pr_{\pi}(k^\star\in\widehat{\mathcal K}_\pi)
}_{\text{confidence}}
-\underbrace{
\gamma_t|\widehat{\mathcal K}_\pi|
}_{\text{latency}}
\Bigr].
\label{eq:dp}
\end{equation}
The penalty $\gamma_t$ is updated online from estimates of fused-round latency per additional draft.  We use a dynamic program to optimize (\ref{eq:dp}), avoiding exhaustive enumeration. We provide further details in
Suppl.~\ref{suppl:anchor_selection_policies}. Table~\ref{tab:qwen14-anchor-ablation} shows that the adaptive draft selection achieves longer acceptance than heuristic policies at matched draft counts.

\begin{table}[ht!]
\centering
\small
\setlength{\tabcolsep}{3pt}
\renewcommand{\arraystretch}{1.1}
\begin{tabular*}{\columnwidth}
{@{\extracolsep{\fill}}lrr@{}}
\toprule
& \multicolumn{2}{c}{$\tau \uparrow$} \\
\cmidrule(lr){2-3}
Provisional acceptance policy & $M=3$ & $M=5$ \\
\midrule
Top-$M$ (draft confidence) & 3.84 & 4.14 \\
Top-$M$ (micro-verifier)   & 3.92 & 4.23 \\
Consecutive (micro-verifier) & 5.04 & 5.24 \\
Uniform (micro-verifier)     & 5.24 & 5.36 \\
Dynamic Programming & \textbf{5.29} & \textbf{5.42} \\
\bottomrule
\end{tabular*}
\caption{\textbf{Provisional acceptance policy ablation on Qwen3-8B.} We report mean acceptance length $\tau$ per full-model forward pass pooled across SPEED-Bench 16K and 32K under greedy decoding at fixed parallel draft counts $M \in \{3, 5\}$.}
\label{tab:qwen14-anchor-ablation}
\end{table}

\subsection{Architecture}
\label{sec:method_architecture}

The \methodname{} architecture comprises three components: (i) a row-gated LoRA adapter that enables parallel drafting on the frozen target backbone, (ii) a bigram correction head that refines top-$K$ draft logits conditioned on the previously selected token, and (iii) a lightweight micro-verifier which estimates token-level acceptance probabilities to guide prefix selection for next-round drafting.

\subsubsection{Shared Backbone for Fused Verification and Drafting}

The pretrained backbone parameters $\theta$ remain frozen and are shared across verification and drafting.  A single LoRA adapter with trainable parameters $\theta_\Delta$ serves all parallel drafts, following the row-gated formulation in
Sec.~\ref{subsec:speculative-decoding-with-a-unified-backbone}.
A gate $h_t\in\{0,1\}$ enables the LoRA
residual on drafting rows ($h_t=1$) and disables it on
verification rows ($h_t=0$), allowing both modes
to execute in one forward pass. For Transformer-based targets, we apply LoRA to the attention
query, key, value, and output projections. For hybrid
attention--recurrent targets, we also adapt selected input and output projections in the recurrent layers.

A structured attention mask preserves causal verification while
allowing bidirectional attention within each next-round drafting block. See Suppl.~\ref{suppl:mask} for the formal
definition and Figure~\ref{fig:fused-attention-mask-b3} for an example. The drafting adapter adds 400M--1B parameters
across the evaluated 8B--27B models (Table~\ref{tab:drafter-parameters}).

\paragraph{Verification.}
Verification rows $i=1, \ldots, B$ retain the target model's causal attention and cannot attend to drafting rows. With the drafting adapter disabled, they compute the target conditionals $p_\theta( \mathbf{x}^{i+1} \mid\mathbf{x}^{1:i}, \mathbf{c})$.

\paragraph{Next-Round Drafting.}
For each provisional acceptance length $\hat{k}_i$, we prepare
$B$ future-query rows at logical positions
$\hat{k}_i+1,\ldots,\hat{k}_i+B$. Newly introduced query positions $j>B$ use \texttt{[MASK]} embeddings.
For query positions $\hat{k}_i<j\le B$ covered by the current proposal, we reuse the corresponding
draft probabilities to initialize next-round queries with
soft token embeddings, computed as probability-weighted
combinations of candidate input embeddings
(see Suppl.~\ref{suppl:training-config}). 

Query rows attend only to the cached context $\mathbf c$,
the proposal prefix $\mathbf{x}^{1:\hat{k}_i}$, and their own block.
Attention among these query rows is bidirectional and
different drafting blocks are isolated.
With the drafting adapter enabled, each block predicts
next-round token marginals
$\{q_{\theta,\theta_\Delta}(
\mathbf{x}^{j}\mid\mathbf{x}^{1:\hat{k}_i},\mathbf c)
\}_{j=\hat{k}_i+1}^{\hat{k}_i+B}$.

\subsubsection{Bigram Correction Head}
We refine parallel draft logits using a lightweight bigram
correction head conditioned on the previously selected token,
inspired by prior correction heads~\citep{cheng2026dspark,inco2026dflash2}. At position $i$, let $\mathbf h^i$ denote the drafting hidden state and $\mathbf e_{\mathbf{x}^{i-1}}$ the target
model's frozen input embedding of the previously selected token.
We retain the $K$ vocabulary tokens with the highest draft logits. Let $\boldsymbol{\ell}_i\in\mathbb R^K$ collect these logits, and let $\mathbf O_i\in\mathbb R^{K\times d}$ denote the
corresponding frozen output embeddings, where $d$ is the output-embedding dimension. Learned projections $W_h$, $W_e$, and $W_o$ map the drafting
state, preceding-token embedding, and candidate output
embeddings into a shared 256-dimensional space.

We compute all $K$ corrected logits together:
\begin{equation}
\mathbf s_i
=
\lambda\,\boldsymbol{\ell}_i
+
\mathbf O_i W_o^\top
\operatorname{MLP}\!\left(
W_h\mathbf h^i + W_e\mathbf e_{\mathbf{x}^{i-1}}
\right),
\end{equation}
where $\mathbf s_i\in\mathbb R^K$, $\lambda$ is a learned
scalar, and the MLP has a 256-dimensional output. Token selection proceeds left to right: at each position,
we normalize $\mathbf s_i$ over the retained candidate set
and select a token greedily or by sampling. The head adds $\approx$2--4M parameters.

Compared with DSpark's Markov head, which produces a
predecessor-dependent correction over the full vocabulary
\citep{cheng2026dspark}, our correction also conditions on
the current drafting state and is evaluated only for the
top-$K$ candidates.
DFlash2 combines projected features through elementwise gating
\citep{inco2026dflash2}, whereas our head uses an MLP to learn
nonlinear mixing of the drafting state and preceding-token
representation.

\begin{table}[t]
\centering
\small
\setlength{\tabcolsep}{2.2pt}
\begin{tabular}{@{}lcccc@{}}
\toprule
Target & EAGLE-3 & DFlash & DSpark & \methodname{} \\
\midrule
Qwen3-8B       & 302M & 1.0B & 1.1B & 497M \\
Qwen3-14B      & 498M & 1.8B & 1.9B & 679M \\
Qwen3.8-27B    & 514M & 1.8B & 2.0B & 997M \\
Gemma4-26B-A4B & 133M & 430M & 564M & 373M \\
\bottomrule
\end{tabular}
\caption{\textbf{Added parameters across drafters.}
Architecture details are provided in Suppl.~\ref{suppl:model-arch}.}
\label{tab:drafter-parameters}
\end{table}

\subsubsection{Micro-Verifier for Provisional Acceptance}
\label{sec:micro_verifier}

The provisional acceptance policy $\pi$ uses acceptance estimates from a lightweight micro-verifier $g_\phi$. The micro-verifier reuses features $\mathbf h^{1:B}$ already
computed during drafting to predict token-level target-acceptance
probabilities:
\begin{equation}
    \mathbf{a}_\phi (\mathbf{x}^{1:B})
    =
    g_\phi\bigl(
        \mathbf{h}^{1:B},
        \mathbf{x}^{1:B},
        \mathbf{c}
    \bigr)
    \label{eq:predicted_acceptance}
\end{equation}
\noindent where $\mathbf a_\phi(\mathbf x^{1:B})\in[0,1]^B$ contains
one predicted acceptance probability per proposal token.

Reusing contextualized drafting features allows us to implement $g_\phi$ as
a compact Transformer with about 3M parameters.
Increasing its depth yields only marginal gains in decoding progress per target-model forward pass
(Table~\ref{tab:mv-depth-ablation}).
The micro-verifier incurs negligible overhead,
accounting for only $1.45$--$3.75\%$ of the decoding round latency (Table~\ref{tab:micro-verifier-overhead}).

\newenvironment{speedbenchtabular}{%
  \setlength{\tabcolsep}{2.5pt}
  \setlength{\aboverulesep}{0pt}
  \setlength{\belowrulesep}{0pt}
  \renewcommand{\arraystretch}{1.08}
  \begin{tabular}{
      l
      *{3}{c}>{\columncolor{avggray}}c
      *{3}{c}>{\columncolor{avggray}}c
      *{3}{c}>{\columncolor{avggray}}c
      *{3}{c}>{\columncolor{avggray}}c
      *{3}{c}>{\columncolor{avggray}}c|
      >{\columncolor{avggray}}c
  }
  \toprule
  ISL
  & \multicolumn{4}{c}{1K}
  & \multicolumn{4}{c}{2K}
  & \multicolumn{4}{c}{8K}
  & \multicolumn{4}{c}{16K}
  & \multicolumn{4}{c}{32K}
  & \multicolumn{1}{c}{Overall} \\
  \cmidrule(lr){2-5}
  \cmidrule(lr){6-9}
  \cmidrule(lr){10-13}
  \cmidrule(lr){14-17}
  \cmidrule(lr){18-21}
  Entropy
  & H & M & L & \emph{Avg}
  & H & M & L & \emph{Avg}
  & H & M & L & \emph{Avg}
  & H & M & L & \emph{Avg}
  & H & M & L & \emph{Avg}
  & \emph{Avg} \\
  \midrule
}{%
  \bottomrule
  \end{tabular}
}

\newenvironment{acceptancelengthtabular}{%
  \setlength{\tabcolsep}{2.5pt}
  \setlength{\aboverulesep}{0pt}
  \setlength{\belowrulesep}{0pt}
  \begin{tabular}{ll*{9}{c}>{\columncolor{avggray}}c}
  \toprule
  & & \multicolumn{3}{c}{Math}
  & \multicolumn{3}{c}{Code}
  & \multicolumn{3}{c}{Chat}
  & \\
  \cmidrule(lr){3-5}
  \cmidrule(lr){6-8}
  \cmidrule(lr){9-11}
  & Drafter
  & GSM8K & MATH & AIME25
  & MBPP & HumanEval & LCB
  & MT-Bench & Alpaca & Arena-Hard
  & \multirow{-2}{*}{\emph{Avg}} \\
  \midrule
}{%
  \bottomrule
  \end{tabular}
}
\subsection{Training}
\label{sec:method_training}

We jointly train the drafting LoRA adapter, bigram correction head, and micro-verifier while keeping the pretrained backbone frozen, as summarized in Alg.~\ref{alg:dunify_training}.

Let $\theta$ denote the frozen backbone parameters, and
$\theta_\Delta$, $\psi$, and $\phi$ the trainable parameters
of the drafting adapter, bigram head, and micro-verifier,
respectively. Each sampled prefix contributes an initial draft block and one self-conditioned next-round block. We pool losses over valid tokens from both rounds. Below, $i$ indexes these tokens, and expectations denote empirical averages over the indicated valid positions.

For the $i$-th token, let $p_i$ be the frozen target model's next-token distribution conditioned on the corresponding prefix, $q_i$ the raw draft distribution, and $\mathbf y^i$ the saved trajectory token.
With $\operatorname{TV}(p,q)=\frac12\lVert p-q\rVert_1$,
the drafting loss is
\begin{equation}
\mathcal L_{\mathrm{draft}}
=
\mathbb E_i\!\left[
\lambda_{\mathrm{TV}}\operatorname{TV}(p_i,q_i)
-\lambda_{\mathrm{CE}}\log q_i(\mathbf y^i)
\right]
\end{equation}
\noindent where $\lambda_{\mathrm{TV}}$ and
$\lambda_{\mathrm{CE}}$ are the fixed scalar weights for the TV and cross-entropy terms, respectively.

For the bigram head, let
$\mathcal C_i=\operatorname{TopK}(q_i)$,
$p_i^K=p_i(\cdot\mid\mathcal C_i)$, and
$r_i^\psi=\operatorname{softmax}_{\mathcal C_i}(\mathbf{s}_i)$ for corrected logits $\mathbf{s}_i$.
Let $\mathcal I_K=\{i:\mathbf y^i\in\mathcal C_i\}$.
The bigram loss is
\begin{equation}
\mathcal L_{\mathrm{bigram}}
=
\lambda_{\mathrm{TV}} \mathbb E_i[\operatorname{TV}(p_i^K,r_i^\psi)]
-
\lambda_{\mathrm{CE}} \mathbb E_{i\in\mathcal I_K}[\log r_i^\psi(\mathbf y^i)].
\end{equation}
We detach draft features and raw logits so this loss updates only $\psi$.

For each block with $k$ accepted draft candidates, let $\mathbf{x}^i$ denote the proposed token at position $i$; $\mathcal{I}_{\text{MV}}$ indexes the $k$ accepted candidates and up to $\max(1, \lfloor k/2 \rfloor)$ subsequent candidate positions within the block (Suppl.~\ref{suppl:optimization}). We optimize $a_\phi(\mathbf{x}^i) \in [0, 1]$ using binary cross-entropy with soft acceptance-probability targets:
\begin{equation}
\label{eq:loss-microverifier}
\mathcal{L}_{\text{microverify}} = \mathbb{E}_{i \in \mathcal{I}_{\text{MV}}}\, \mathrm{BCE}\!\left(a_\phi(\mathbf{x}^i),\,\min\!\left(1,\, \frac{p_i(\mathbf{x}^i)}{r_i^\psi(\mathbf{x}^i)}\right)\right).
\end{equation}

Each component is normalized over its respective valid
positions. We optimize the joint objective with a single
backward pass and optimizer update:
\begin{equation}
\mathcal L_{\mathrm{joint}}
=
\mathcal L_{\mathrm{draft}}
+
\mathcal L_{\mathrm{bigram}}
+
\mathcal L_{\mathrm{microverify}}.
\label{eq:joint_loss}
\end{equation}

\begin{table}[ht!]
\centering
\footnotesize
\setlength{\tabcolsep}{4pt}
\renewcommand{\arraystretch}{0.96}
\setlength{\aboverulesep}{0.3ex}
\setlength{\belowrulesep}{0.3ex}
\caption{
\textbf{Acceptance length $\tau$ per target forward
on the SPEED-Bench throughput split: greedy decoding.}
Each input sequence length (ISL) averages high-, mixed-, and low-entropy groups.
Targets and drafters use BF16.
}
\label{tab:speedbench-throughput-greedy-small}
\begin{tabular}{@{}ll*{5}{r}
  >{\columncolor{avggray}[\tabcolsep][0pt]}l@{}}
\toprule
 & ISL & 1K & 2K & 8K & 16K & 32K & Avg. \\
\midrule
\multicolumn{8}{@{}l}{\textbf{Qwen3-8B}} \\
\multirow{2}{*}{\textit{Off-the-shelf}}
 & DFlash & 3.9 & 4.1 & 3.1 & 2.5 & 1.8 & 3.1 \\
 & DSpark & 4.0 & 4.1 & 3.6 & 3.4 & 3.1 & 3.7 \\
\cmidrule(l){2-8}
\multirow{4}{*}{\textit{Train-matched}}
 & EAGLE-3 & 3.5 & 3.6 & 3.5 & 3.5 & 3.2 & 3.5 \\
 & DFlash & 3.3 & 3.5 & 3.5 & 3.3 & 2.9 & 3.3 \\
 & DSpark & 3.6 & 3.8 & 3.7 & 3.5 & 3.2 & 3.6 \\
 & FuseSpec & \textbf{4.4} & \textbf{4.8} & \textbf{5.7} & \textbf{5.7} & \textbf{5.0} & \textbf{5.1} \\
\midrule
\multicolumn{8}{@{}l}{\textbf{Qwen3-14B}} \\
\multirow{2}{*}{\textit{Off-the-shelf}}
 & DFlash & 3.5 & 3.6 & 3.5 & 3.4 & 3.2 & 3.4 \\
 & DSpark & 3.8 & 4.0 & 3.7 & 3.7 & 3.6 & 3.8 \\
\cmidrule(l){2-8}
\multirow{4}{*}{\textit{Train-matched}}
 & EAGLE-3 & 3.2 & 3.4 & 3.4 & 3.5 & 3.3 & 3.4 \\
 & DFlash & 3.1 & 3.3 & 3.3 & 3.2 & 2.9 & 3.2 \\
 & DSpark & 3.4 & 3.6 & 3.6 & 3.5 & 3.2 & 3.5 \\
 & FuseSpec & \textbf{4.3} & \textbf{4.7} & \textbf{5.2} & \textbf{5.7} & \textbf{4.5} & \textbf{4.9} \\
\midrule
\multicolumn{8}{@{}l}{\textbf{Qwen3.8-27B}} \\
\multirow{2}{*}{\textit{Off-the-shelf}}
 & DFlash2 & 4.2 & 4.3 & 3.9 & 4.0 & 4.0 & 4.1 \\
 & DSpark & 3.9 & 4.0 & 3.7 & 3.8 & 3.8 & 3.8 \\
\cmidrule(l){2-8}
\multirow{4}{*}{\textit{Train-matched}}
 & EAGLE-3 & 3.5 & 3.6 & 3.4 & 3.2 & 3.1 & 3.4 \\
 & DFlash & 3.4 & 3.6 & 3.6 & 3.5 & 3.3 & 3.5 \\
 & DSpark & 3.7 & 3.9 & 4.0 & 3.8 & 3.5 & 3.8 \\
& FuseSpec & \textbf{4.4} & \textbf{4.7} & \textbf{5.3} & \textbf{5.7} & \textbf{5.5} & \textbf{5.1} \\
\midrule
\multicolumn{8}{@{}l}{\textbf{Gemma4-26B-A4B}} \\
\multirow{2}{*}{\textit{Off-the-shelf}}
 & DFlash & 3.3 & 3.4 & 3.1 & 3.1 & 3.1 & 3.2 \\
 & DSpark & 3.5 & 3.5 & 3.1 & 2.9 & 2.9 & 3.2 \\
\cmidrule(l){2-8}
\multirow{4}{*}{\textit{Train-matched}}
 & EAGLE-3 & 3.0 & 2.9 & 2.2 & 2.0 & 1.9 & 2.4 \\
 & DFlash & 3.0 & 2.9 & 2.5 & 2.5 & 2.6 & 2.7 \\
 & DSpark & 3.1 & 3.1 & 2.6 & 2.6 & 2.7 & 2.8 \\
 & FuseSpec & \textbf{4.3} & \textbf{4.6} & \textbf{5.1} & \textbf{4.7} & \textbf{4.8} & \textbf{4.7} \\
\bottomrule
\end{tabular}
\end{table}

\begin{table}[ht!]
\centering
\footnotesize
\setlength{\tabcolsep}{4pt}
\renewcommand{\arraystretch}{0.96}
\setlength{\aboverulesep}{0.3ex}
\setlength{\belowrulesep}{0.3ex}
\caption{
\textbf{Acceptance length $\tau$ per target forward pass
on the SPEED-Bench throughput split: non-greedy decoding.} We use $T=0.7$ for Qwen \citep{qwen3technicalreport} and $T=1$ for Gemma \citep{gemmateam2026gemma4}.
Each input sequence length (ISL) averages high-, mixed-, and low-entropy groups.
Targets and drafters use BF16.
}
\label{tab:speedbench-throughput-nongreedy-small}
\begin{tabular}{@{}ll*{5}{r}
  >{\columncolor{avggray}[\tabcolsep][0pt]}l@{}}
\toprule
 & ISL & 1K & 2K & 8K & 16K & 32K & Avg. \\
\midrule
\multicolumn{8}{@{}l}{\textbf{Qwen3-8B}} \\
\multirow{2}{*}{\textit{Off-the-shelf}}
 & DFlash & 3.5 & 3.6 & 2.7 & 2.2 & 1.6 & 2.7 \\
 & DSpark & 3.9 & 3.9 & 3.4 & 3.3 & 2.9 & 3.5 \\
\cmidrule(l){2-8}
\multirow{4}{*}{\textit{Train-matched}}
 & EAGLE-3 & 3.2 & 3.4 & 3.3 & 3.2 & 3.0 & 3.2 \\
 & DFlash & 3.2 & 3.3 & 3.2 & 3.1 & 2.7 & 3.1 \\
 & DSpark & 3.4 & 3.6 & 3.5 & 3.4 & 3.0 & 3.4 \\
 & FuseSpec & \textbf{4.3} & \textbf{4.6} & \textbf{5.5} & \textbf{5.5} & \textbf{5.0} & \textbf{5.0} \\

\midrule
\multicolumn{8}{@{}l}{\textbf{Qwen3-14B}} \\
\multirow{2}{*}{\textit{Off-the-shelf}}
 & DFlash & 3.3 & 3.4 & 3.2 & 3.2 & 3.0 & 3.2 \\
 & DSpark & 3.7 & 3.8 & 3.5 & 3.5 & 3.4 & 3.6 \\
\cmidrule(l){2-8}
\multirow{4}{*}{\textit{Train-matched}}
 & EAGLE-3 & 3.1 & 3.2 & 3.2 & 3.3 & 3.1 & 3.2 \\
 & DFlash & 3.0 & 3.1 & 3.1 & 3.1 & 2.7 & 3.0 \\
 & DSpark & 3.3 & 3.4 & 3.4 & 3.3 & 3.1 & 3.3 \\
& FuseSpec & \textbf{4.1} & \textbf{4.5} & \textbf{5.1} & \textbf{5.4} & \textbf{4.5} & \textbf{4.7} \\
\midrule
\multicolumn{8}{@{}l}{\textbf{Qwen3.8-27B}} \\
\multirow{2}{*}{\textit{Off-the-shelf}}
 & DFlash2 & 4.1 & 4.1 & 3.8 & 3.9 & 3.9 & 3.9 \\
 & DSpark & 3.8 & 3.9 & 3.6 & 3.6 & 3.7 & 3.7 \\
\cmidrule(l){2-8}
\multirow{4}{*}{\textit{Train-matched}}
 & EAGLE-3 & 3.4 & 3.4 & 3.2 & 3.1 & 3.0 & 3.2 \\
 & DFlash & 3.3 & 3.4 & 3.5 & 3.3 & 3.1 & 3.3 \\
 & DSpark & 3.6 & 3.8 & 3.8 & 3.7 & 3.4 & 3.7 \\
 & FuseSpec & \textbf{4.5} & \textbf{4.6} & \textbf{5.3} & \textbf{5.7} & \textbf{5.4} & \textbf{5.1} \\
\midrule
\multicolumn{8}{@{}l}{\textbf{Gemma4-26B-A4B}} \\
\multirow{2}{*}{\textit{Off-the-shelf}}
 & DFlash & 2.9 & 2.9 & 2.7 & 2.6 & 2.6 & 2.7 \\
 & DSpark & 3.3 & 3.4 & 3.0 & 2.7 & 2.7 & 3.0 \\
\cmidrule(l){2-8}
\multirow{4}{*}{\textit{Train-matched}}
 & EAGLE-3 & 2.7 & 2.6 & 2.0 & 1.9 & 1.8 & 2.2 \\
 & DFlash & 2.7 & 2.6 & 2.3 & 2.2 & 2.3 & 2.4 \\
 & DSpark & 3.0 & 2.9 & 2.5 & 2.4 & 2.6 & 2.7 \\
& FuseSpec & \textbf{4.2} & \textbf{4.4} & \textbf{4.8} & \textbf{4.7} & \textbf{4.7} & \textbf{4.5} \\
\bottomrule
\end{tabular}
\end{table}

\begin{table*}[ht!]
\centering
\small
\caption{
\textbf{Average acceptance length $\tau$ per target forward pass across math, code, and chat benchmarks: greedy decoding.} Methods use a maximum draft length of 16 tokens;
off-the-shelf checkpoints use their recommended draft lengths of 8 or 16 tokens. Targets and drafters use BF16.
}
\label{tab:acceptance-length-general}

\begin{acceptancelengthtabular}
\multicolumn{12}{l}{\textbf{Qwen3-8B}} \\
\multirow{3}{*}{\textit{Off-the-shelf}}
& Uno
& 3.03 & 3.51 & 3.10
& 2.51 & 2.92 & 3.37
& 2.08 & 1.87 & 2.21
& 2.73 \\
& DFlash 
& 6.22 & 7.86 & 7.11
& \textbf{5.68} & \textbf{6.39} & 7.09
& 3.38 & 2.92 & 3.44
& 5.57 \\
& DSpark 
& 6.46 & 6.41 & 5.86
& 5.48 & 5.84 & 5.80
& \textbf{3.96} & \textbf{3.75} & 3.63
& 5.24 \\
\cmidrule(l){2-12}
\multirow{4}{*}{\textit{Train-matched}}
& EAGLE-3
& 5.28 & 6.70 & 6.33
& 4.35 & 4.92 & 5.98
& 3.07 & 2.61 & 3.09
& 4.70 \\
& DFlash
& 5.19 & 6.75 & 6.30
& 4.23 & 4.72 & 6.15
& 2.99 & 2.56 & 3.07
& 4.66 \\
& DSpark
& 5.89 & 7.69 & 7.13
& 4.79 & 5.34 & 6.91
& 3.21 & 2.69 & 3.25
& 5.21 \\
& FuseSpec & \textbf{6.84} & \textbf{8.20} & \textbf{7.55} & 5.32 & 6.09 & \textbf{7.35} & 3.66 & 3.23 & \textbf{3.92} & \textbf{5.79} \\

\midrule
\multicolumn{12}{l}{\textbf{Qwen3-14B}} \\
\multirow{2}{*}{\textit{Off-the-shelf}}
& DFlash 
& 6.05 & 5.90 & 5.36
& 4.85 & 5.22 & 5.30
& 3.50 & 3.31 & 3.18
& 4.74 \\
& DSpark 
& 6.50 & 6.38 & 5.86
& 5.43 & 5.77 & 5.73
& \textbf{3.92} & \textbf{3.77} & 3.48
& 5.20 \\
\cmidrule(l){2-12}
\multirow{4}{*}{\textit{Train-matched}}
& EAGLE-3
& 5.49 & 6.95 & 6.45
& 4.41 & 5.07 & 6.12
& 3.12 & 2.65 & 3.00
& 4.81 \\
& DFlash
& 5.26 & 6.69 & 6.20
& 4.17 & 4.75 & 6.00
& 2.94 & 2.57 & 2.94
& 4.61 \\
& DSpark
& 6.03 & 7.65 & 7.02
& 4.73 & 5.40 & 6.74
& 3.16 & 2.71 & 3.12
& 5.17 \\
& FuseSpec & \textbf{7.21} & \textbf{8.41} & \textbf{7.60} & \textbf{5.51} & \textbf{6.15} & \textbf{7.36} & 3.82 & 3.28 & \textbf{3.85} & \textbf{5.91} \\

\midrule
\multicolumn{12}{l}{\textbf{Qwen3.8-27B}} \\
\multirow{2}{*}{\textit{Off-the-shelf}}
& DFlash2 
& 6.14 & 6.30 & 6.01
& 6.00 & 6.61 & 4.64
& \textbf{3.93} & \textbf{3.66} & \textbf{3.82}
& 5.24 \\
& DSpark 
& 5.69 & 5.60 & 5.37
& 5.58 & 6.38 & 4.41
& 3.70 & 3.51 & 3.41
& 4.85 \\
\cmidrule(l){2-12}
\multirow{4}{*}{\textit{Train-matched}}
& EAGLE-3
& 6.31 & 6.98 & 6.46
& 5.52 & 6.95 & 4.18
& 3.28 & 2.93 & 3.13
& 5.08 \\
& DFlash
& 5.85 & 6.69 & 6.28
& 5.08 & 6.49 & 4.03
& 3.20 & 2.85 & 3.11
& 4.84 \\
& DSpark
& 6.70 & 7.69 & 7.18
& 5.80 & 7.58 & 4.56
& 3.42 & 3.00 & 3.29
& 5.47 \\
& FuseSpec & \textbf{7.91} & \textbf{8.19} & \textbf{7.35} & \textbf{6.50} & \textbf{8.77} & \textbf{4.77} & 3.85 & 3.42 & 3.81 & \textbf{6.06} \\

\midrule
\multicolumn{12}{l}{\textbf{Gemma4-26B-A4B}} \\
\multirow{2}{*}{\textit{Off-the-shelf}}
& DFlash 
& 5.83 & 6.48 & 5.86
& 4.76 & 6.05 & 4.59
& 2.93 & 2.55 & 2.74
& 4.64 \\
& DSpark 
& 5.88 & 5.75 & 5.21
& 4.82 & 5.53 & 4.51
& 3.32 & 3.06 & 2.95
& 4.56 \\
\cmidrule(l){2-12}
\multirow{4}{*}{\textit{Train-matched}}
& EAGLE-3
& 5.26 & 6.05 & 5.65
& 4.24 & 5.28 & 4.59
& 2.83 & 2.54 & 2.61
& 4.34 \\
& DFlash
& 5.08 & 6.13 & 5.76
& 4.19 & 5.08 & 4.56
& 2.82 & 2.52 & 2.61
& 4.31 \\
& DSpark
& 5.76 & 6.90 & 6.49
& 4.61 & 5.74 & 5.11
& 2.97 & 2.62 & 2.70
& 4.77 \\
& FuseSpec & \textbf{7.69} & \textbf{8.27} & \textbf{7.64} & \textbf{5.94} & \textbf{7.43} & \textbf{6.01} & \textbf{3.87} & \textbf{3.55} & \textbf{3.66} & \textbf{6.01} \\

\end{acceptancelengthtabular}
\end{table*}

\subsection{Efficient Serving with Optimized Kernels}
\label{subsec:efficient_serving_with_optimized_kernels}

We integrate FuseSpec into SGLang through a serving patch \citep{zheng2024sglang}, retaining its HTTP interface, tokenization, and request queuing while using an optimized backend for prefill and decoding.

\paragraph{FuseSpec-Specific Optimizations.}
We pack verification and next-round drafting into one backbone pass,
amortizing target-weight reads~\citep{liu2026tidar} while preserving
row-gated adaptation. Joint attention kernels process both verifier and draft queries
with their respective masks. Conditional CUDA graphs and pre-captured
paths for different parallel draft counts keep selection, proposal
generation, micro-verification, acceptance, and KV-cache and
recurrent-state updates on device, avoiding per-round host
synchronization during captured decoding~\citep{nvidiaConditionalGraphs}.

Fused micro-verifier kernels reduce launch overhead and intermediate memory traffic. For the bigram correction head, we precompute and cache projected token embeddings and fuse on-device logit corrections while preserving sequential token dependencies.

\paragraph{Method-Agnostic Optimizations.}
We reuse standard fused serving kernels where applicable---including normalization, RoPE, activation, and quantization fusions---to reduce intermediate memory traffic \citep{zheng2024sglang,ye2025flashinfer}. For the evaluated hardware, we tune GEMM and attention configurations for each model and context length, accounting for the matrix shapes used by each method, and cache kernel execution plans. For the reported serving
comparisons, we apply these optimizations to the baselines wherever applicable and match target-model precision, quantization, and evaluation conditions.

\newenvironment{speedbenchcategorytabular}{%
  \setlength{\tabcolsep}{6pt}
  \setlength{\aboverulesep}{0pt}
  \setlength{\belowrulesep}{0pt}
  \begin{tabular}{l*{11}{c}|>{\columncolor{avggray}}c}
  \toprule
  & Code & Math & Reason. & Multiling. & Human. & QA & RAG
  & Roleplay & STEM & Summ. & Writing & \emph{Avg} \\
  \midrule
}{%
  \bottomrule
  \end{tabular}
}

\begin{figure*}[t]
\centering
\includegraphics[
    width=1\textwidth,
    height=\textheight,
    keepaspectratio
]{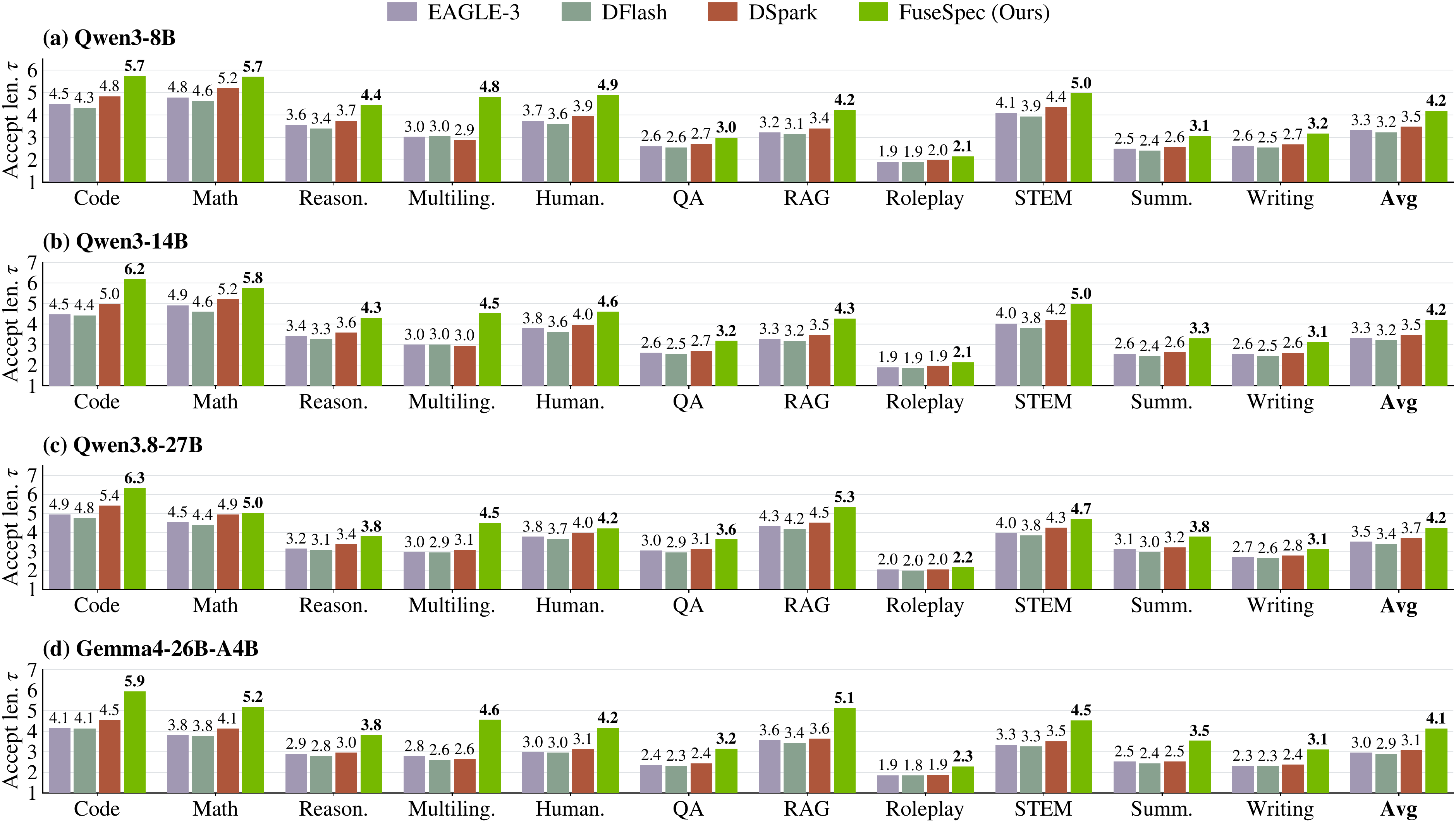}
\caption{
\textbf{Average acceptance length $\tau$ per target forward pass across SPEED-Bench categories: greedy decoding.} All methods are train-matched.
Targets and drafters use BF16.
}
\label{fig:qualitative}
\end{figure*}

\begin{figure*}[t]
\centering
\includegraphics[
    width=\textwidth,
    height=0.25\textheight,
    keepaspectratio
]{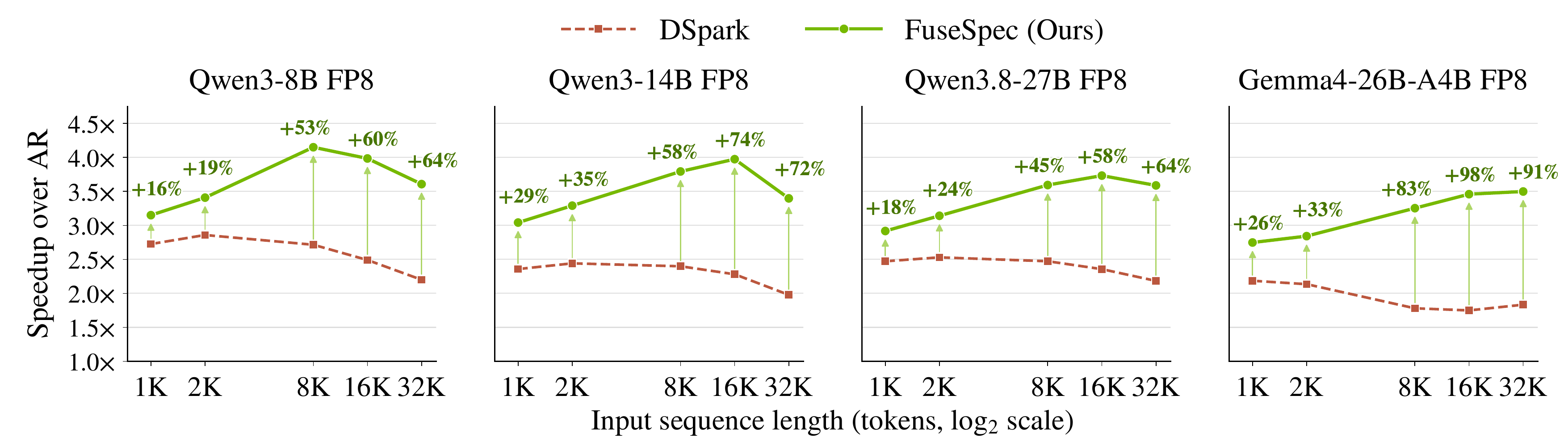}
\caption{\textbf{Speedup over AR ($\times$) across SPEED-Bench input lengths.} Methods are train-matched and use FP8 (NVFP4 for Gemma4 MoE experts) on a GB200 GPU at concurrency 1 with drafts of $\leq16$ tokens.}
\label{fig:draft-budget-round-latency}
\end{figure*}

\begin{figure}[t]
\centering
\includegraphics[
    width=.49\textwidth,
    height=\textheight,
    keepaspectratio
]{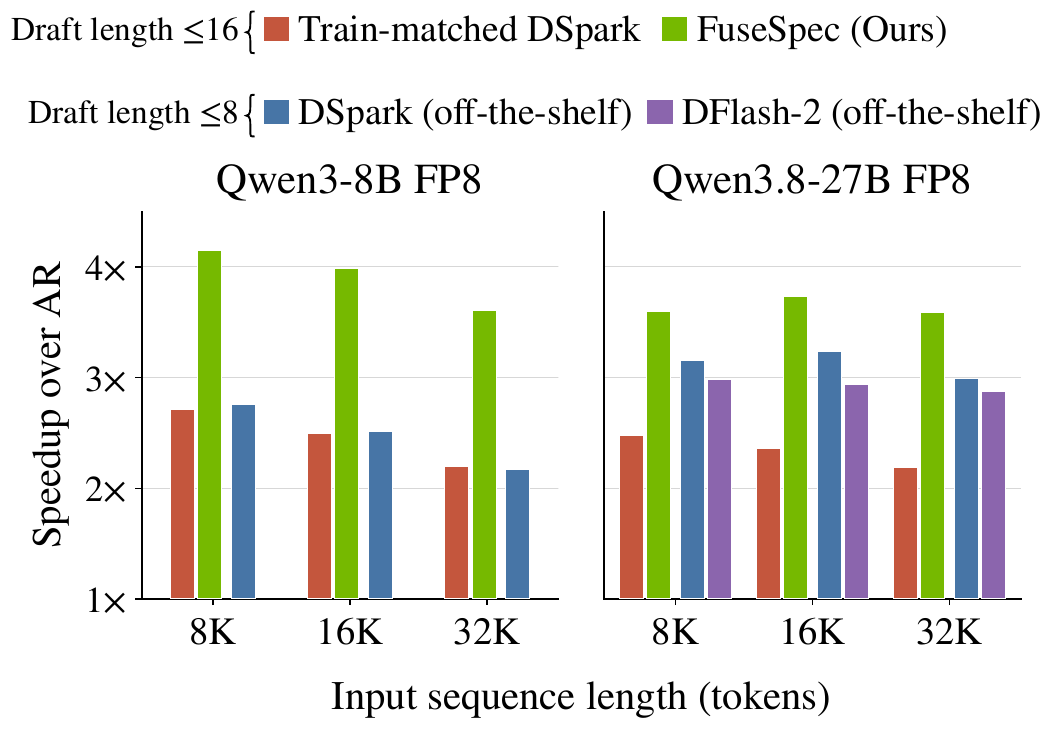}
\caption{\textbf{Decoding speedup over AR ($\times$) across input lengths on SPEED-Bench: greedy decoding.} Methods use FP8 execution on a single GB200 at concurrency 1.
Off-the-shelf checkpoints use their recommended draft lengths of 8 tokens.}
\label{fig:decoding_speed_off_the_shelf}
\end{figure}

\section{Experimental Results}
\label{sec:exps}

We evaluate \methodname{} against speculative
decoding baselines DFlash \citep{chen2026dflash}, DSpark \citep{cheng2026dspark}, and EAGLE-3 \citep{li2026eagle3} across target models ranging from 8B to 27B parameters. Our evaluation includes baselines trained under a matched protocol (train-matched) and publicly available checkpoints (off-the-shelf) specified in Suppl.~\ref{suppl:third-party}. We also evaluate off-the-shelf DFlash2 \citep{inco2026dflash2} on Qwen3.8-27B and Uno \citep{sahoo2026unlocking} on Qwen3-8B. Uno shares a backbone for drafting and verification but executes them in separate forward passes.

Our primary evaluation uses SPEED-Bench~\citep{abramovich2026speed},
covering three entropy regimes and five input lengths (1K--32K)
in its throughput split and 11 domains in its qualitative split.
We also evaluate nine math, code, and chat benchmarks.
We report accepted tokens per target forward ($\tau$), decode
throughput (tokens/s), and speedup over autoregressive (AR) decoding.
Acceptance measurements use BF16 backbones; throughput uses FP8
with our optimized GPU implementation.
Train-matched drafters use verification windows of at most 16 tokens.
Off-the-shelf drafters use recommended windows of 8 tokens,
or 16 for Gemma4-26B-A4B drafters and Qwen3-8B DFlash.

\subsection{Experimental Setup}
We evaluate drafters on Qwen3-8B and Qwen3-14B
\citep{qwen3technicalreport}, Qwen3.8-27B \citep{qwen38},
and Gemma4-26B-A4B \citep{gemmateam2026gemma4}. We train \methodname{} and baseline drafters EAGLE-3~\citep{li2026eagle3}, DFlash~\citep{chen2026dflash}, and DSpark~\citep{cheng2026dspark} using a balanced mixture of math, code, chat, and STEM
prompts from the Nemotron post-training corpus
\citep{NemotronPostTrainingDatasetV2}. Checkpoint release locations are listed in Suppl.~\ref{suppl:checkpoint_availability}.
All train-matched methods use the same target checkpoints,
training prompts, and model-specific chat templates.
We provide training details in Suppl.~\ref{suppl:training-config}.

For each target, all methods share the same evaluation prompts,
tokenizer, and target-model chat template, with reasoning mode
disabled. For FuseSpec, we cap the number of parallel next-round drafts at $M_{\max}=5$ for Qwen3-8B,
Qwen3-14B, and Gemma4-26B-A4B, and $M_{\max}=2$ for
Qwen3.8-27B. Exact target verification determines token
acceptance.

We measure decode throughput using FP8 backbone execution on a single GB200 GPU at concurrency one (a single active
request), a setting also examined in prior speculative decoding
evaluations~\citep{chen2026dflash,inco2026dflash2}.
This setting targets latency-sensitive, single-user generation,
including on-device and edge applications with limited
opportunities for batching. Decoding in this regime is often
memory-bandwidth bound; \methodname{} amortizes target-weight
reads by fusing verification and next-round drafting in a single
forward pass. Further evaluation details appear in
Suppl.~\ref{suppl:eval_details}.

\definecolor{avggray}{gray}{0.93}
\providecommand{\sbcell}[2]{#1\,{\footnotesize\textcolor{black!70}{(#2$\times$)}}}
\providecommand{\sbbestcell}[2]{{\bfseries\boldmath\sbcell{#1}{#2}}}
\providecommand{\qualcell}[2]{\shortstack{#1\\{\footnotesize(#2$\times$)}}}
\providecommand{\qualbestcell}[2]{{\bfseries\boldmath\qualcell{#1}{#2}}}
\newenvironment{sbprojectedtabular}{%
  \setlength{\tabcolsep}{4.0pt}
  \renewcommand{\arraystretch}{1.12}
\begin{tabular}{@{}l|ccc>{\columncolor{avggray}}c
                       ccc>{\columncolor{avggray}}c@{}}
  \toprule
  & \multicolumn{4}{c}{DSpark} & \multicolumn{4}{c}{FuseSpec} \\
  \cmidrule(lr){2-5}\cmidrule(lr){6-9}
  ISL & High & Mixed & Low & Avg. & High & Mixed & Low & Avg. \\
  \midrule
}{\bottomrule\end{tabular}}

\providecommand{\sbcell}[2]{#1\,{\scriptsize($#2\times$)}}
\providecommand{\sbbestcell}[2]{\textbf{#1}\,{\scriptsize($#2\times$)}}

\providecommand{\sbcell}[2]{}
\providecommand{\sbbestcell}[2]{}
\renewcommand{\sbcell}[2]{%
  #1\,{\scriptsize\textcolor{black}{($#2\times$)}}}
\renewcommand{\sbbestcell}[2]{%
  \sbcell{\textbf{#1}}{#2}}
\begin{table*}[t]
\centering
\small
\setlength{\tabcolsep}{6pt}
\setlength{\aboverulesep}{0pt}
\setlength{\belowrulesep}{0pt}
\caption{\textbf{Measured decode throughput on the SPEED-Bench
throughput split under greedy decoding ($T=0$).}
All methods use FP8 on a single GB200 GPU at concurrency 1, with three
measured repeats per prompt and a 2,048-token output cap. Gemma uses NVFP4 experts.}
\label{tab:tps_speedbench_quantitative}
\begin{subtable}{\textwidth}
\centering
\caption{Average throughput (tokens/s) across high, mixed, and low entropy. Parentheses show speedup over AR decoding.}
\label{tab:tps_speedbench_quantitative_avg}
\begin{adjustbox}{max width=\linewidth}
\begin{tabular}{l*{5}{c}|>{\columncolor{avggray}}c}
\toprule
Drafter & 1K & 2K & 8K & 16K & 32K & \emph{Avg.} \\
\midrule
\multicolumn{7}{@{}l}{\textbf{Qwen3-8B}} \\
\midrule
DSpark
& \sbcell{945}{2.73}
& \sbcell{980}{2.86}
& \sbcell{877}{2.72}
& \sbcell{764}{2.49}
& \sbcell{612}{2.20}
& \sbcell{836}{2.62} \\
\methodname{}
& \sbbestcell{1,092}{3.15}
& \sbbestcell{1,168}{3.41}
& \sbbestcell{1,340}{4.15}
& \sbbestcell{1,222}{3.98}
& \sbbestcell{1,004}{3.61}
& \sbbestcell{1,165}{3.65} \\
\midrule
\multicolumn{7}{@{}l}{\textbf{Qwen3-14B}} \\
\midrule
DSpark
& \sbcell{593}{2.36}
& \sbcell{607}{2.44}
& \sbcell{571}{2.40}
& \sbcell{519}{2.28}
& \sbcell{413}{1.98}
& \sbcell{541}{2.30} \\
\methodname{}
& \sbbestcell{764}{3.04}
& \sbbestcell{818}{3.29}
& \sbbestcell{903}{3.79}
& \sbbestcell{904}{3.97}
& \sbbestcell{710}{3.40}
& \sbbestcell{820}{3.49} \\
\midrule
\multicolumn{7}{@{}l}{\textbf{Qwen3.8-27B}} \\
\midrule
DSpark
& \sbcell{385}{2.47}
& \sbcell{393}{2.53}
& \sbcell{378}{2.47}
& \sbcell{356}{2.36}
& \sbcell{322}{2.18}
& \sbcell{367}{2.41} \\
\methodname{}
& \sbbestcell{455}{2.92} 
& \sbbestcell{488}{3.14} 
& \sbbestcell{549}{3.59} 
& \sbbestcell{564}{3.73} 
& \sbbestcell{529}{3.59} 
& \sbbestcell{517}{3.39} \\
\midrule
\multicolumn{7}{@{}l}{\textbf{Gemma4-26B-A4B}} \\
\midrule
DSpark
& \sbcell{710}{2.19}
& \sbcell{688}{2.14}
& \sbcell{543}{1.78}
& \sbcell{509}{1.75}
& \sbcell{499}{1.83}
& \sbcell{590}{1.95} \\
\methodname{}
& \sbbestcell{893}{2.75}
& \sbbestcell{915}{2.84}
& \sbbestcell{993}{3.25}
& \sbbestcell{1,007}{3.46}
& \sbbestcell{952}{3.50}
& \sbbestcell{952}{3.14} \\
\bottomrule
\end{tabular}
\end{adjustbox}
\end{subtable}

\vspace{6pt}
\begin{subtable}{\textwidth}
\centering
\caption{Throughput (tokens/s) on low-entropy workloads. Parentheses show speedup over AR decoding.}
\label{tab:tps_speedbench_quantitative_low}
\begin{adjustbox}{max width=\linewidth}
\begin{tabular}{l*{5}{c}|>{\columncolor{avggray}}c}
\toprule
Drafter & 1K & 2K & 8K & 16K & 32K & \emph{Avg.} \\
\midrule
\multicolumn{7}{@{}l}{\textbf{Qwen3-8B}} \\
\midrule
DSpark
& \sbcell{985}{2.83}
& \sbcell{1,081}{3.15}
& \sbcell{649}{2.01}
& \sbcell{472}{1.53}
& \sbcell{418}{1.50}
& \sbcell{721}{2.25} \\
\methodname{}
& \sbbestcell{1,289}{3.70}
& \sbbestcell{1,446}{4.21}
& \sbbestcell{1,651}{5.11}
& \sbbestcell{1,445}{4.70}
& \sbbestcell{1,172}{4.19}
& \sbbestcell{1,401}{4.37} \\
\midrule
\multicolumn{7}{@{}l}{\textbf{Qwen3-14B}} \\
\midrule
DSpark
& \sbcell{641}{2.54}
& \sbcell{631}{2.53}
& \sbcell{468}{1.96}
& \sbcell{361}{1.58}
& \sbcell{318}{1.51}
& \sbcell{484}{2.05} \\
\methodname{}
& \sbbestcell{935}{3.71}
& \sbbestcell{1,043}{4.18}
& \sbbestcell{1,058}{4.43}
& \sbbestcell{1,068}{4.68}
& \sbbestcell{850}{4.05}
& \sbbestcell{991}{4.20} \\
\midrule
\multicolumn{7}{@{}l}{\textbf{Qwen3.8-27B}} \\
\midrule
DSpark
& \sbcell{468}{3.00}
& \sbcell{493}{3.17}
& \sbcell{434}{2.85}
& \sbcell{365}{2.41}
& \sbcell{327}{2.22}
& \sbcell{418}{2.74} \\
\methodname{} 
& \sbbestcell{626}{4.01} 
& \sbbestcell{720}{4.63} 
& \sbbestcell{855}{5.61} 
& \sbbestcell{876}{5.80} 
& \sbbestcell{834}{5.66} 
& \sbbestcell{782}{5.13} \\
\midrule
\multicolumn{7}{@{}l}{\textbf{Gemma4-26B-A4B}} \\
\midrule
DSpark
& \sbcell{880}{2.70}
& \sbcell{823}{2.55}
& \sbcell{474}{1.55}
& \sbcell{407}{1.40}
& \sbcell{446}{1.64}
& \sbcell{606}{2.00} \\
\methodname{}
& \sbbestcell{1,247}{3.83}
& \sbbestcell{1,283}{3.98}
& \sbbestcell{1,553}{5.09}
& \sbbestcell{1,550}{5.32}
& \sbbestcell{1,498}{5.52}
& \sbbestcell{1,426}{4.71} \\
\bottomrule
\end{tabular}
\end{adjustbox}
\end{subtable}
\end{table*}

\subsection{Acceptance Length per Target Forward Pass}
On SPEED-Bench's throughput split, \methodname{} achieves
the highest overall acceptance lengths per target forward pass $\tau$ across all four targets under
greedy decoding (Tables~\ref{tab:speedbench-throughput-greedy-small}, \ref{tab:speedbench-throughput-greedy}), improving over train-matched DSpark by 36--67\%
(and over off-the-shelf DSpark by 29--48\%).
Under non-greedy decoding (Tables~\ref{tab:speedbench-throughput-nongreedy-small}, \ref{tab:speedbench-throughput-nongreedy}), gains over train-matched DSpark range from
39--69\% (31--50\% over off-the-shelf DSpark).
For Qwen3-14B under greedy decoding, the relative gain over train-matched DSpark
increases from 28.1\% at 1K context to 62.6\% at 16K,
reaching $2.18\times$ train-matched DSpark's $\tau$ on low-entropy
inputs at 32K (and 12.8\% at 1K to 54.6\% at 16K, reaching $1.88\times$
at 32K low-entropy, relative to off-the-shelf DSpark).

On SPEED-Bench's qualitative split under greedy decoding
(Fig.~\ref{fig:qualitative}), \methodname{} achieves the highest
mean acceptance length per forward pass $\tau$ across 11 domains for all four targets, exceeding
train-matched DSpark by 14--35\% (14.4\% on Qwen3.8-27B,
20.6\% on Qwen3-8B, 21.2\% on Qwen3-14B, and 34.5\% on Gemma4-26B-A4B).
Gains are largest on multilingual inputs at 46--73\%, despite
training only on Nemotron's math, code, chat, and STEM partitions.

Across nine additional math, code, and chat benchmarks,
\methodname{} achieves 11--26\% higher mean $\tau$ than
train-matched DSpark in Table~\ref{tab:acceptance-length-general}. Across targets, \methodname{} uses at least 34\% fewer
additional parameters than DSpark
(Table~\ref{tab:drafter-parameters}).

\subsection{Decode Throughput}
Figure~\ref{fig:ablation-parallel-drafts} quantifies the cost of increasing
the parallel draft budget $M$. For Qwen3-14B in FP8 on GSM8K evaluation,
increasing $M$ from 1 to 8 raises profiled round latency by 40\%. Whereas moving from $M=1$ to $5$ raises GSM8K acceptance length by 20\%
for a 19\% latency increase, extending $M$ from 5 to 8 adds only 0.8\%
in acceptance length at an additional 18\% latency cost. This motivates balancing
candidate-prefix coverage against the additional forward cost,
rather than preparing drafts from every possible prefix
\citep{liu2026tidar}. Figure~\ref{fig:ablation-parallel-drafts-across-m} compares
FuseSpec decoding round latencies with AR and DSpark across all four
target models at 32K context.

\methodname{} exceeds DSpark's mean throughput by 39\% on
Qwen3-8B, 41\% on Qwen3.8-27B, 52\% on Qwen3-14B, and 61\% on
Gemma4-26B-A4B across input-length--entropy groups under greedy
decoding (Figure~\ref{fig:draft-budget-round-latency}; Table~\ref{tab:tps_speedbench_quantitative}).
Gains peak at $3.8\times$ on low-entropy Gemma4 inputs at 16K. Gemma4's MoE lets \methodname{} reuse pretrained experts,
while DSpark's drafter scales with hidden width.

In Figure~\ref{fig:decoding_speed_off_the_shelf}, we additionally compare against public DSpark and DFlash2
checkpoints using their recommended draft length of 8 tokens. Because training and draft length affect both
acceptance and latency, these results complement our controlled
comparison with train-matched DSpark, which is retrained on the
same data as \methodname{} and uses the same maximum draft length of 16 tokens.

\definecolor{catshade}{gray}{0.92}
\newcommand{\sr}{\rowcolor{catshade}}

\definecolor{nldgreen}{HTML}{E8F3E7}

\subsection{Ablations}
We assess the impact of the key inference and training choices in \methodname{} on decoding progress and latency. 

\paragraph{Parallel Drafts.}
Figure~\ref{fig:ablation-parallel-drafts} varies the number of parallel drafts $M$ for Qwen3-14B FP8, comparing accepted tokens per forward $\tau$ with profiled decoding-round latency on 500 GSM8K prompts. Larger $M$ prepares continuations from more candidate accepted prefixes but increases compute per round. Increasing $M$ from 1 to 2 raises $\tau$ by 9.7\% with only a 2.0\% latency increase. Additional drafts exhibit diminishing returns:
increasing $M$ from 5 to 8 improves $\tau$ by only 0.8\%, while increasing round latency by 18\%.
Figure~\ref{fig:ablation-parallel-drafts-across-m} shows how decoding-round latency varies with the number of parallel drafts across target models.

\paragraph{Prefix Selection Policy.}
Table~\ref{tab:qwen14-anchor-ablation} compares prefix-selection policies on Qwen3-8B across SPEED-Bench 16K and 32K under greedy decoding at fixed parallel draft counts $M \in \{3, 5\}$; policy definitions appear in Suppl.~\ref{app:anchor-selection-ablations}.
The micro-verifier learns a mapping from draft features to
acceptance probabilities. Using these learned scores for top-$M$ selection improves $\tau$
from $3.84$ to $3.92$ at $M=3$ and from $4.14$ to $4.23$ at
$M=5$, compared with using drafter confidence.
Our dynamic program achieves the highest reported $\tau$,
improving over top-$M$ selection by drafter confidence by
31--38\% and by micro-verifier confidence by 28--35\%.

\begin{figure}[t]
\centering
\includegraphics[
    width=.49\textwidth,
    height=\textheight,
    keepaspectratio
]{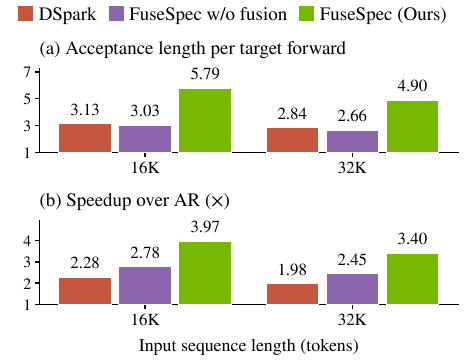}
\caption{\textbf{Ablation against sequential self-speculative decoding on Qwen3-14B.} All methods are train-matched. We report acceptance length and speedups on the SPEED-Bench throughput split with FP8 serving on a GB200 GPU at concurrency~1.}
\label{fig:q14_controlled_baselines}
\end{figure}

\paragraph{Fused Self-Speculative Decoding.}
We compare FuseSpec with a sequential variant that drafts and verifies
in separate target-model passes~\citep{molchanov2026solospec, fu2026nemotronlabsdiffusion, samragh2025solospec, sahoo2026unlocking}.
On Qwen3-14B at 16K and 32K, FuseSpec increases acceptance per
target forward by 84--91\% and throughput by 39--43\%
(Fig.~\ref{fig:q14_controlled_baselines}).
We also ablate selective next-round drafting~\citep{molchanov2026solospec}
in Suppl.~\ref{sec:selective_drafting_ablation}
(Fig.~\ref{fig:selective_drafting_ablation}).

\paragraph{Training Configuration.}
We ablate training and micro-verifier design choices in
Suppl.~\ref{suppl:ablations} by training with various configurations for 10K iterations. Self-conditioning initializes overlapping tail
positions with detached token-embedding mixtures from the previous
draft distribution. On Qwen3-8B at 16K and 32K context, it adds
no parameters and increases acceptance lengths $\tau$ from $4.78$ to $4.84$ relative to \texttt{[MASK]}-only
initialization (Table~\ref{tab:self_conditioning_ablation}).
In Table~\ref{tab:mv-depth-ablation}, we show that a deeper micro-verifier improves acceptance length per target forward. In Table~\ref{tab:mv-taps-fixed-layers4}, increasing the number of target layers whose output features are used to condition the micro-verifier improves average acceptance lengths, but gains diminish at 6 layers.

\newcommand{\tpfcell}[2]{%
  \makecell{#1\\[-1pt]{\scriptsize #2}}%
}

\newcommand{\ablgain}[2]{%
  \shortstack{#1\\[-1pt]
  {\scriptsize\textcolor{green!50!black}{(+#2\%)}}}}
\newcommand{\ablloss}[2]{%
  \shortstack{#1\\[-1pt]
  {\scriptsize\textcolor{red!70!black}{(-#2\%)}}}}
\newcommand{\ablbestgain}[2]{%
  \shortstack{\textbf{#1}\\[-1pt]
  {\scriptsize\textcolor{green!50!black}{\textbf{(+#2\%)}}}}}

\section{Related Work and Discussion}
\label{sec:related-work-discussion-conclusion}

\paragraph{Comparison to Speculative Decoding with Lightweight Drafters.}
Standard speculative decoding methods typically rely on
lightweight drafters, including small standalone models
\citep{leviathan2023fast} and auxiliary prediction heads such as
Medusa and Hydra \citep{cai2024medusa,ankner2024hydra}.
ReDrafter uses a recurrent drafting module
\citep{cheng2024recurrent}. DeepSeek-V3 jointly trains multi-token prediction modules
with the target backbone and reuses them for speculative
decoding \citep{liu2024deepseek}, while FastMTP aligns MTP
training with multi-step inference \citep{cai2025fastmtp}.
PARD and PARD-2 use compact parallel draft models
\citep{an2026pard,an2026pard2}.
Among compact target-conditioned drafters, EAGLE generates proposals autoregressively using target-model features
\citep{li2024eagle,li2024eagle2,li2026eagle3}.
DFlash predicts token blocks in parallel conditioned on target
features \citep{chen2026dflash}, while DSpark adds a lightweight sequential
correction head \citep{cheng2026dspark}. DFlash2 extends DFlash with a lightweight selector that scores
candidate pairs at adjacent positions and local convolutions
that model dependencies within draft blocks
\citep{inco2026dflash2}.

Prior work reports reduced acceptance beyond the initial
training window for DFlash \citep{chen2026dflash} and
long-context degradation in certain EAGLE-3 checkpoints
\citep{abramovich2026speed}.
\methodname{} instead uses the full frozen target backbone
for drafting. We amortize this computation by preparing
next-round continuations from a small set of selected prefixes
in the same forward pass that verifies the current proposal.
Using the target model's pretrained capacity for drafting may
help maintain draft--target agreement at longer contexts and
across domains, consistent with our long-context results.

\paragraph{Comparison to Speculative Decoding with a Unified Backbone.}
\citet{fu2026nemotronlabsdiffusion} combine parallel drafting with AR verification in a shared
model; their linear self-speculation mode uses separate backbone passes for drafting and verification. Uno \citep{sahoo2026unlocking} equips a pretrained AR model with gated adapters for parallel
drafting, following \citet{samragh2025solospec}, executing drafting and verification separately. \methodname{} combines verification of the current proposal with selective next-round drafting in a single backbone pass, guided by features already produced during drafting.

\paragraph{Comparison to Quadratic Parallel Decoding.}
Quadratic decoding variants \citep{samragh2025solospec,liu2026tidar,fu2026nemotronlabsdiffusion} prepare next-round drafts conditioned on every possible accepted prefix. Exhaustive coverage with length-$B$ drafts requires $O(B^2)$ provisional drafting positions. \methodname{} instead uses micro-verifier predictions to select $M$ candidate prefixes, requiring $O(MB)$ drafting positions.

\paragraph{Limitations.}
The micro-verifier may miss a useful accepted-prefix boundary, limiting decoding progress. More candidates improve coverage but add compute and memory,
which may reduce gains at higher concurrency. Evaluating higher concurrency and resource-constrained edge hardware remains future work.

\section{Conclusion}
We introduce \methodname{}, a self-speculative decoding framework that turns a frozen target model into its own parallel drafter, combining exact verification and selective next-round drafting in one backbone pass. A lightweight micro-verifier reuses drafting features to restrict provisional drafting to a small set of prefixes, while row-gated adaptation and structured attention preserve exact target verification. Across 8B--27B targets, \methodname{} increases committed tokens per forward pass, improves real-hardware throughput, and generalizes beyond the drafter training context.

\FloatBarrier
\ifdefined\FuseSpecNVIDIA
{
  \small
  \bibliographystyle{unsrtnat}
  \bibliography{references}
}
\else
\bibliography{references}
\bibliographystyle{mlsys2025}
\fi
\appendix
\onecolumn
\tableofcontents
\clearpage

\twocolumn
\section{Training Algorithm}
\label{suppl:training}

Algorithm~\ref{alg:dunify_training} summarizes our training
procedure. We jointly train the drafting adapter, bigram
correction head, and micro-verifier while keeping the target
backbone frozen. At inference, next-round drafting depends on
predictions from earlier rounds through both the selected
provisional prefixes and the draft-token embeddings carried
into the next round. We use self-conditioning
\citep{chen2022analog,jabri2022scalable,jo2026loopholing}
to train the drafter to consume these model-generated inputs.

For each prefix sampled from a saved target trajectory, we
generate an initial draft and apply exact target verification.
We then construct a self-conditioned next-round drafting block
using the same prefix-selection and embedding-carry policies
as at inference. Both drafting rounds receive clean-teacher
supervision. We pool the component losses across both rounds
before a single backward pass and optimizer update.

\begin{algorithm}[t]
\caption{\methodname{} training}
\label{alg:dunify_training}
\begin{algorithmic}[1]
\raggedright
\Require Frozen backbone $F_\theta$, draft adapter $\theta_\Delta$, bigram correction head $b_\psi$, micro-verifier $g_\phi$, provisional acceptance policy $\pi$,
saved trajectories $\mathcal R$, draft length $B$, parallel draft budget $M$

\While{not converged}
    \State $\mathcal L\gets 0$
    \State Sample prefixes $\mathbf c$ and saved continuations
           $\mathbf y$ from $\mathcal R$

    \vspace{1em}
    \Function{PrepareProposal}{$q,\mathbf h,\mathbf c$}
         \State $\tilde{q}\gets b_\psi(q,\mathbf h)$ \Comment{bigram correction}
         \State $\mathbf{x} \sim \tilde{q}$
        \State $\mathbf a_\phi\gets
               g_\phi(\mathbf h,\mathbf x,\mathbf c)$
        \State \Return $(\tilde q,\mathbf x,\mathbf a_\phi)$
    \EndFunction

    \vspace{1em}
    \Statex 
        \textbf{\textit{Drafting and provisional acceptance}}
    \State $p, \{q,\mathbf h\} \gets
           F_{\theta,\theta_\Delta}
           (\mathbf m^{1:B})$
           \Comment{draft A}
           
    \State $(\tilde q,\mathbf x,\mathbf a_\phi)\gets
       \Call{PrepareProposal}{q,\mathbf h,\mathbf c}$
    \State $\mathcal L\gets
           \mathcal L_{\rm draft}
            +\mathcal L_{\rm bigram}
           +\mathcal L_{\rm microverify}$
    \State $\hat k_1,\ldots,\hat k_M\gets
           \pi(\mathbf{a}_\phi, \tilde q)$ \Comment{provisional acceptance}

    \vspace{1em}
    \Statex \textbf{\textit{Fused verification \& drafting}}
    \State $\mathbf x_{\rm in}\gets
           [\mathbf x
           \circ\mathbf m_{\hat k_1}^{1:B}
           \circ\cdots\circ\mathbf m_{\hat k_M}^{1:B}]$
    \State $p,
           \{q_{\hat k_i},\mathbf h_{\hat k_i}\}_{i=1}^{M}
           \gets F_{\theta,\theta_\Delta}
           (\mathbf x_{\rm in}, q)$
           \Comment{verify / draft}
\State $k^\star\gets
       \Call{Verify}{\mathbf x^{1:\hat k_M},p,\tilde q}$
\State $k^\dagger \gets
       \max\{\hat k_i:\hat k_i\le k^\star\}$
       \Comment{compatible prefix}
\State $\mathbf{c} \gets \mathbf{c} \circ \mathbf{x}^{1:k^\star}$ \Comment{accumulate context}

    \State $(\tilde q,\mathbf x,\mathbf a_\phi)\gets
       \Call{PrepareProposal}{q_{k^\dagger},\mathbf h_{k^\dagger},\mathbf c}$
       
    \State $\mathcal L\gets \mathcal{L} +
           \mathcal L_{\rm draft}
            +\mathcal L_{\rm bigram}
           +\mathcal L_{\rm microverify}$

   \vspace{1em}

    \State Backpropagate once; jointly update $(\theta_\Delta,\psi,\phi)$
\EndWhile
\State \Return $\theta_\Delta,\psi,\phi$
\end{algorithmic}
\end{algorithm}

\section{Experimental Details}
\label{sec:exp-details}
We provide training details in Suppl.~\ref{suppl:training-config} and evaluation details in Suppl.~\ref{suppl:eval_details}.

\subsection{Training Details}
\label{suppl:training-config}

We describe the component architectures, offline data collection,
and optimization procedure used to train \methodname{}.
Training jointly optimizes the drafting adapter, bigram correction
head, and micro-verifier on saved target-model trajectories
while keeping the pretrained backbone frozen.

\subsubsection{Model Architecture}
\label{suppl:model-arch}
\methodname{} augments the frozen target backbone with a drafting
LoRA adapter and two lightweight auxiliary heads. Table~\ref{tab:mv-architecture} summarizes the micro-verifier and bigram correction head architectures.

\paragraph{Draft Blocks.}
\methodname{} uses draft blocks of 16 physical positions.
Fresh drafting queries contain 16 mask embeddings.
Before verification, we fill the first proposal position
with an authoritative target token, leaving up to
15 additional draft candidates.

\paragraph{Query Embedding Reuse.}
Let $q(\mathbf{x}^j) \in [0,1]$ denote the raw draft probability of
token $\mathbf{x}^j$ at position $j$. Let $\mathcal C_j$ contain its 64 highest-probability non-\texttt{[MASK]}
tokens, and let $\mathbf e_\mathbf{x}$ denote token $\mathbf{x}$'s frozen backbone
input embedding.

At overlapping query positions $\hat{k}_i<j\le B$, we use
\begin{equation}
\widetilde{\mathbf e}^{\,j}
=
\operatorname{sg}\!\left(
\frac{
\sum_{\mathbf x\in\mathcal C_j} q^j(\mathbf x)\mathbf e_{\mathbf x}
}{
\sum_{\mathbf x\in\mathcal C_j} q^j(\mathbf x)
}
\right),
\end{equation}
where $\operatorname{sg}$ stops gradients during training.
Newly introduced query positions $j>B$ use \texttt{[MASK]} embeddings. The same construction is used during training and inference.

\paragraph{Drafting LoRA Adapter.}
The drafting adapter uses rank-$512$ LoRA updates
($\alpha=1024$, zero dropout) on the attention query, key,
value, and output projections for Qwen3-8B, Qwen3-14B,
and Gemma4-26B-A4B. For Qwen3.8-27B, it adapts these
attention projections and the gated delta network's
\texttt{in\_proj\_qkv} and \texttt{out\_proj} modules.
The adapters contain 491M, 671M, 990M, and 368M parameters for Qwen3-8B, Qwen3-14B, Qwen3.8-27B,
and Gemma4-26B-A4B, respectively, excluding the
frozen backbone and prediction heads.

\paragraph{Bigram Correction Head.} A separate bigram correction head with projection width 256
rescores the drafter's top-256 candidates using draft hidden
states, preceding-token embeddings, and candidate output
embeddings. In the same model order, the head contains
3.41M, 4.20M, 4.20M, and 2.43M parameters.

\paragraph{Micro-Verifier.}
The micro-verifier is a four-layer causal context transformer
with hidden width 176, eight attention heads, FFN width 704,
a 32-token context window, and zero dropout. Its inputs include
backbone hidden states, candidate-token embeddings, and causal
context features, without additional scalar features derived
from draft probabilities. Including its input projection,
it contains 2.95M, 3.31M, 3.31M, and 2.50M parameters for
Qwen3-8B, Qwen3-14B, Qwen3.8-27B, and Gemma4-26B-A4B,
respectively.

\paragraph{Training Precision.} The frozen target backbone computes in BF16, while the LoRA adapter weights and residuals, micro-verifier, and bigram correction head are kept and computed in FP32 (with LoRA residuals cast back to BF16 when added to the base projections).

\subsubsection{Offline Data Collection}
We collect target-model trajectories using prompts from the math,
code, chat, and STEM portions of Nemotron Post-Training Dataset
v2~\citep{NemotronPostTrainingDatasetV2}.
Qwen targets use greedy decoding, $T=0.7$, and $T=1.0$;
Gemma uses greedy decoding and $T=1.0$.
After discarding empty prompts, prompts exceeding 4,096 rendered
tokens, and completions shorter than 32 tokens, each target's corpus
contains approximately 1.58 million retained trajectories,
except Qwen3-14B, which contains approximately 1.34 million.
Prompt identities can recur across temperature arms.
The corpora store token trajectories; teacher and draft features
are recomputed during optimization.

Collection permits at most 4,096 rendered prompt tokens,
including chat-template tokens, and 2,048 generated completion
tokens. Overlength prompts are discarded rather than truncated.
Training uses variable-length causal prefixes under each target's
native attention architecture. Each stored prompt--completion
trajectory spans at most 6,144 tokens.

\subsubsection{Optimization}
\label{suppl:optimization}
We initialize the drafting adapter, micro-verifier, and bigram
correction head from scratch and train them jointly while
keeping the pretrained backbone frozen.
We use 50,000 optimizer updates for Qwen3-8B, Qwen3-14B, Gemma4-26B-A4B, and Qwen3.8-27B. For each target, these updates correspond to less than
one pass over its saved-trajectory training corpus.

We use AdamW with $(\beta_1,\beta_2)=(0.9,0.999)$,
$\epsilon=10^{-8}$, weight decay 0.01, a gradient-clipping
threshold of 1, and random seed 672. Peak learning rates are
$10^{-4}$ for the drafting adapter and $10^{-3}$ for the
micro-verifier and bigram correction head. We use 20 warmup
updates followed by cosine decay over the remaining updates.

Both the drafting and bigram-correction losses combine TV
and cross-entropy with weights 2.7 and 0.3, respectively. The bigram-correction loss is evaluated over the drafter's
top-256 candidates. Both losses use positional weights
$\exp(-j/7)$, where $j$ is the zero-based position within
the drafting block; position 0 receives supervision when valid. For the micro-verifier loss (Eq.~\ref{eq:loss-microverifier}), each block is scored by replaying target verification under the trajectory's sampling settings to obtain $k \in \{0, \dots, B - 1\}$ accepted draft candidates (capped at valid candidate slots). The support $\mathcal{I}_{\text{MV}}$ includes candidate positions $j \in \{1, \dots, \min(B - 1,\, k + \max(1, \lfloor k/2 \rfloor))\}$ intersected with valid slots, keeping accepted and rejected supervision balanced within each block.

Following the batching procedure used by DSpark \citep{cheng2026dspark}, we batch
complete rollouts and target the baselines' mean number of
drafting blocks per update, counting both drafting rounds.
The target global budgets $N_{\mathrm{blk}}$ are 1,972 for
Qwen3-8B, 1,880 for Qwen3-14B, 2,618 for Qwen3.8-27B,
and 2,043 for Gemma4-26B-A4B.

For update $t$, we reduce the target block budget by the surplus
$c_{t-1}$ carried over from earlier updates, with a minimum of
512 blocks. We then accumulate complete rollouts until their
total block count $n_t$ satisfies
\begin{equation}
\begin{aligned}
n_t &\geq \max(512, N_{\mathrm{blk}}-c_{t-1}),\\
c_t &= c_{t-1}+n_t-N_{\mathrm{blk}}.
\end{aligned}
\end{equation}
The updated surplus $c_t$ counts toward the next update's budget, with $c_0=0$.

Training frontiers are distributed across GPUs and processed
in packed microbatches. For each loss, numerators and their
corresponding normalization denominators are pooled across
both drafting rounds and all GPUs. Each logical batch produces one optimizer update.

\begin{table}[t]
\centering
\small
\setlength{\tabcolsep}{4pt}
\renewcommand{\arraystretch}{1.08}
\begin{tabular}{@{}p{0.28\columnwidth}p{0.66\columnwidth}@{}}
\toprule
Component & Specification \\
\midrule
\multicolumn{2}{@{}l}{\textit{Micro-verifier}} \\
\addlinespace[3pt]
Draft features
& First/final-layer state fusion concatenated with
same-position token embedding ($2H$ total) \\
\addlinespace[3pt]
Input projection
& $2H\to176$; shared across context and draft rows \\
\addlinespace[3pt]
Context / draft
& Up to 32 verified tokens + 16 draft positions;
learned positional embeddings \\
\addlinespace[3pt]
Transformer
& 4 pre-norm layers; hidden size 176 \\
\addlinespace[3pt]
Attention
& 8 heads; draft positions attend to verified
context and their causal draft prefix \\
\addlinespace[3pt]
Feed-forward
& Width 704, GELU; dropout 0 \\
\addlinespace[3pt]
Output
& $176\to1$ + sigmoid; acceptance probability per position \\
\addlinespace[3pt]
Parameters
& 2.50--3.31M \\
\midrule
\multicolumn{2}{@{}l}{\textit{Bigram correction head}} \\
\addlinespace[3pt]
Inputs
& Draft hidden state, preceding selected-token embedding,
and candidate LM-head row \\
\addlinespace[3pt]
Projections
& Three bias-free $H\to256$ projections \\
\addlinespace[3pt]
Correction MLP
& Summed state/predecessor projections;
$256\to512\to256$, SiLU \\
\addlinespace[3pt]
Candidate scores
& Learned scaling of draft logits plus a dot-product
correction against projected candidate representations \\
\addlinespace[3pt]
Candidate set
& Top 256 draft candidates per position;
tokens selected sequentially \\
\addlinespace[3pt]
Parameters
& 2.43--4.20M \\
\bottomrule
\end{tabular}
\caption{\textbf{\methodname{} micro-verifier and bigram correction head architectures.}
$H$ is the target hidden width.
Counts exclude frozen backbone parameters and embeddings.}
\label{tab:mv-architecture}
\end{table}

\subsubsection{Baseline Training}
We train DFlash~\citep{chen2026dflash},
DSpark~\citep{cheng2026dspark}, and
EAGLE-3~\citep{li2026eagle3} on the same saved target
trajectories used for \methodname{}.
All three baselines use 16-token drafting windows and
50,000 optimizer updates, running on four nodes with
eight H100 GPUs each.
Following the drafter-depth settings reported in their
respective papers~\citep{li2026eagle3,chen2026dflash,cheng2026dspark},
we use one drafting layer for EAGLE-3 and five for both
DFlash and DSpark.

All baselines use AdamW with a peak learning rate of
$10^{-4}$ and the weight decay, warmup, cosine decay,
and gradient clipping specified above.
Each GPU accumulates complete rollouts until reaching
at least eight 32-token storage blocks; physical drafting
blocks contain 16 tokens.
Each baseline retains its method-specific training objective
and loss normalization.
DFlash and DSpark use loss-decay parameter $\gamma=7$.

\subsection{Evaluation Details}
\label{suppl:eval_details}

We evaluate \methodname{} on SPEED-Bench and nine additional
math, code, and chat benchmarks.

\subsubsection{SPEED-Bench Throughput Split}
The full SPEED-Bench~\citep{abramovich2026speed} throughput
split contains 7,680 prompts across fifteen
entropy--input-length cells. It crosses three entropy
regimes (high, mixed, and low) with five input
sequence lengths: $1\mathrm{K}$, $2\mathrm{K}$,
$8\mathrm{K}$, $16\mathrm{K}$, and $32\mathrm{K}$ tokens.
Each cell contains 512 prompts.
We compute acceptance length $\tau$ from pooled
committed-token and target-backbone decode-forward counts
within each cell. Averages at each input length weight
the three entropy cells equally, and the overall average
weights all fifteen cells equally.

\subsubsection{SPEED-Bench Qualitative Split}
The SPEED-Bench~\citep{abramovich2026speed} qualitative split
contains 713 prompts across eleven domains: code, math,
reasoning, multilingual content, humanities, question answering,
retrieval-augmented generation, roleplay, STEM, summarization,
and writing.

\subsubsection{Math, Code, and Chat Benchmarks}
Our additional nine-benchmark suite follows the DSpark
evaluation setup~\citep{cheng2026dspark}.
The math benchmarks comprise 1,319 GSM8K
examples~\citep{cobbe2021training}, 500 MATH-500
problems~\citep{hendrycks2021measuring}, and 30 AIME~2025
problems~\citep{aime25}.
The code benchmarks comprise 257 MBPP-sanitized
tasks~\citep{austin2021program}, 164 HumanEval
tasks~\citep{chen2021evaluating}, and 1,055 LiveCodeBench
tasks~\citep{jain2025livecodebench}.
The chat benchmarks comprise a fixed 500-prompt subset of
Stanford Alpaca~\citep{alpaca_eval}, 750 Arena-Hard-v2
records~\citep{li2024crowdsourced}, and all 80 two-turn
MT-Bench conversations~\citep{zheng2023judging}. For MT-Bench, we evaluate both turns, conditioning the second
turn on each method's generated first response.

\subsubsection{Prompt and Sampling Configuration}
For each target model, all methods use the same task records
and model-specific prompt-rendering policy. We disable reasoning
mode, apply no prompt truncation, and cap each generation at
2,048 tokens. Greedy decoding uses argmax selection.
Sampled Qwen evaluations use $T=0.7$, top-$k=20$, and
top-$p=0.8$~\citep{qwen3technicalreport,qwen38}.
Sampled Gemma evaluations use $T=1.0$, top-$k=64$, and
top-$p=0.95$~\citep{gemmateam2026gemma4}.
We apply no presence or frequency penalties.

\subsubsection{Prefix-Selection Configuration}
We set the maximum parallel draft count to $M_{\max}=5$
for Qwen3-8B, Qwen3-14B, and Gemma4-26B-A4B, and
$M_{\max}=2$ for Qwen3.8-27B.
\methodname{} uses latency-aware prefix selection with an
adaptive parallel draft count
$M\in\{1,\ldots,M_{\max}\}$.
Shortened continuations require at least 5 valid positions after trimming; selection and recovery rules are detailed in Suppl.~\ref{suppl:anchor_selection_policies}.

\subsubsection{Acceptance Length Reporting}
We define acceptance length $\tau$ as the number of committed
output tokens per physical target-backbone decode forward.
For each benchmark, qualitative domain, or throughput cell,
we pool token and forward counts across generation requests:
\begin{align}
    \tau = \frac{\sum_i N_i}{\sum_i F_i},
\end{align}
where $i$ indexes requests and $N_i$ counts committed generated
tokens before the first \texttt{[EOS]} token and within the output cap,
including correction and bonus tokens.
The denominator $F_i$ counts physical target-backbone decode
forwards. Each fused verification-and-drafting pass counts once.
Prompt prefill and separate auxiliary-drafter forwards
are excluded. For Uno~\citep{sahoo2026unlocking}, drafting and verification
both invoke the shared target backbone and therefore count
as separate physical decode forwards.

\subsubsection{Acceptance Length Inference Settings}
\label{subsec:acceptance_length_inference_settings}

We measure acceptance length per target-backbone
forward using deterministic, single-request BF16 eager inference in SGLang~\citep{zheng2024sglang}. To match standalone
single-token BF16 AR decode arithmetic, we use batch-invariant Triton kernels for packed verification
and drafting. We disable target CUDA graphs, prefix caching, overlap scheduling, chunked prefill, and
nondeterministic GEMM and attention fast paths. Qwen3.8-27B’s gated delta network retains FP32 recurrent states, while Gemma4-26B-A4B uses exact
logical sliding-window boundaries. The micro-verifier
and bigram correction head use BF16 activations and
matrix outputs, with FP32 accumulation and reductions. Both use fixed-configuration, non-autotuned
Triton kernels.

\subsubsection{Decoding Speed Inference Settings}
\label{subsec:decoding_speed_inference_settings}

We measure single-request (concurrency~1) decoding speed on a single
NVIDIA GB200 GPU through our SGLang serving
integration~\citep{zheng2024sglang}, which pairs SGLang's frontend and scheduler with our optimized CUDA backend
(Section~\ref{subsec:efficient_serving_with_optimized_kernels}).
All compared arms (AR, DSpark, DFlash2, and FuseSpec) use matched serving optimizations and target quantization: CUDA graphs, fused SM100 attention kernels, BF16~KV caches, and FP8 dense and vocabulary-head layers (with NVFP4 MoE experts for Gemma4-26B-A4B and FP32 recurrent states for Qwen3.8-27B). FuseSpec's micro-verifier and bigram correction head also run in FP8 with FP32 accumulation and BF16 probability fusion. Measurements use locked GPU clocks ($2062\,\text{MHz}$) without  thermal or power throttling during decode, frozen pre-tuned kernel caches (no online autotuning during timing), and one warmup followed by three timed greedy ($T{=}0$) repeats up to 2,048 generated tokens per prompt.

\subsubsection{Third-Party Baseline Checkpoints}
\label{suppl:third-party}

When checkpoints from the original method authors are unavailable
for a given target model, we use publicly released third-party
checkpoints.
Specifically, we use DeepSeek's DFlash checkpoint for Qwen3-14B
with a configured block size of 7
(\url{https://huggingface.co/deepseek-ai/dflash_qwen3_14b_block7}),
Red Hat AI's DSpark checkpoint for Qwen3.8-27B
with a configured block size of 8
(\url{https://huggingface.co/RedHatAI/Qwen3.8-27B-speculator.dspark}),
and SambaNova's DSpark checkpoint for Gemma4-26B-A4B
with a configured block size of 16
(\url{https://huggingface.co/sambanovasystems/gemma4-26b-a4b-dspark-b16}).
Here, block size refers to each released checkpoint's
\texttt{block\_size} configuration value.

\section{Checkpoint Availability}
\label{suppl:checkpoint_availability}

We will release trained \methodname{} checkpoints, along with the
inference runtime and SGLang patch for serving them, in 
Hugging Face repositories including:
\begin{itemize}
    \item FuseSpec for Qwen3.8-27B 
    \newline(\url{https://huggingface.co/nvidia/FuseSpec-Qwen3.8-27B})
    \newline
    \item FuseSpec for Qwen3-8B \newline(\url{https://huggingface.co/nvidia/FuseSpec-Qwen3-8B})
    \newline
    \item FuseSpec for Qwen3-14B \newline(\url{https://huggingface.co/nvidia/FuseSpec-Qwen3-14B})
    \newline
    \item FuseSpec for Gemma4-26B-A4B \newline(\url{https://huggingface.co/nvidia/FuseSpec-Gemma4-26B-A4B})
\end{itemize}

\section{Prefix Selection Policies}
\label{suppl:anchor_selection_policies}

\subsection{Adaptive Prefix Selection}
\label{sec:latency_aware_prefix_selection}

We jointly select the parallel draft count $M$ and proposal
prefix lengths using (\ref{eq:dp}), balancing expected
progress, prefix length prediction accuracy, and latency. An exact match between a selected and verified prefix length provides a complete next-round draft (a \emph{full successor}); other outcomes may still permit partial draft reuse.

Let $\mathbf{x}^{1:B}$ be the current proposal, where $B$ denotes its valid length, excluding padding; this may be shorter than the full drafting block after continuation reuse. For the production adaptive policy, feasible selections satisfy $1\le\hat{k}_1<\cdots<\hat{k}_M\le B$ and $\hat{k}_M\ge2$. Here, $M$ counts all prepared successor branches.
For partial reuse, we retain a suffix of draft logits and hidden
states from the incoming proposal or a prepared successor,
aligned immediately after the verified prefix.
We fix the first token of the shortened proposal to the
authoritative target token and use the bigram correction head
to select the remaining tokens sequentially, conditioning each
selection on the preceding token.
We call the resulting proposal a \emph{corrected reused tail}.

\paragraph{Combining Drafter and Micro-Verifier Confidence.} To score feasible prefix selections, we estimate conditional
token acceptance probabilities.
For proposal token $\mathbf x^i$, let
$v_i=a_\phi(\mathbf x^i)$ denote the micro-verifier's predicted
acceptance probability, and let $d_i$ denote the drafter's
probability assigned to that token.
We treat $d_i$ as an auxiliary confidence signal and combine
the two estimates using a weighted average in logit space,
giving greater weight to the micro-verifier:
\begin{align}
    b_i=\sigma\!\left(0.8\,\operatorname{logit}(v_i)
+0.2\,\operatorname{logit}(d_i)
\right),
\end{align}
where $\sigma$ is the sigmoid function. We use the effective acceptance estimate
\begin{align}
\widetilde v_i=
\begin{cases}
\max\{v_i,b_i\}, & \text{fresh draft or full successor},\\
v_i, & \text{corrected reused tail}.
\end{cases}
\end{align}
Low draft probabilities can reflect predictive uncertainty
even when the draft and target distributions agree.
We therefore use drafter confidence only to increase the
micro-verifier's estimate.
For shortened continuations retained from an earlier conditioning prefix, we conservatively omit this upward adjustment and use the micro-verifier estimate alone.
\paragraph{Progress and Confidence Estimates.}
Let $S_k$ estimate the probability that the first $k$ proposal
tokens are accepted:
\begin{equation}
S_1=1,\qquad
S_k=\prod_{i=2}^{k}\widetilde v_i
\quad (2\le k\le B).
\end{equation}
For $1\le k<B$, define $w_k=S_k-S_{k+1}$, the estimated
probability that the first $k$ tokens are accepted and the next
is rejected. The remaining mass $S_B$ corresponds to acceptance
of the entire proposal.

Verification is capped at $\hat{k}_M$, so all outcomes reaching
this horizon contribute endpoint mass $S_{\hat{k}_M}$.
The estimated progress and coverage terms are

\begin{align}
\mathbb{E}_{\pi}[k^\star]
&=\sum_{j=1}^{\hat{k}_M}S_j,\\
\Pr_{\pi}(k^\star\in\widehat{\mathcal K}_\pi)
&=S_{\hat{k}_M}
+\sum_{i=1}^{M-1}w_{\hat{k}_i}.
\end{align}
\paragraph{Online Latency Calibration.}
We estimate marginal fused-round latency $\widehat s_t$
(ms per additional draft) from timing pairs with different
draft counts. Pairs must match in context-length bucket,
proposal-width bucket, and tail origin, and occur within
32 rounds. Each contributes its latency difference divided
by its draft-count difference. We initialize $\widehat s_t$
with the mean of the first four estimates, then update an
exponential moving average with weight $1/8$.

Once initialized, and for proposals with at least five valid
positions, we use
$\gamma_t=\lambda_{\mathrm{lat}}\max\{\widehat s_t,0\}$,
with $\lambda_{\mathrm{lat}}=0.5$; otherwise, $\gamma_t=0.12$.
Estimates pool across context and tail groups within each
temperature regime and reset per request.

\paragraph{Dynamic Programming.}
Let $D_m(t)$ denote the largest total coverage weight
obtained by selecting exactly $m$ prefix lengths from $\{1,\ldots,t\}$.
For $m\ge1$ and $1\le t<B$,
\begin{align}
D_m(t)=\max\left\{
D_m(t-1),\;
D_{m-1}(t-1)+w_t
\right\}.
\end{align}
The transitions skip or select prefix length $t$.

For fresh drafts and full successors, no prefix is mandatory:
we initialize $D_0(t)=0$ and assign infeasible states
score $-\infty$.
For corrected reused tails, the production adaptive policy
reserves prefix length $1$ before considering later prefixes.
This branch counts toward $M$, and at least one later
prefix must also be selected, so $M\ge2$.

For each feasible pair $(M,\hat{k}_M)$, the largest prefix
$\hat{k}_M$ is already selected.
The dynamic program therefore chooses the remaining $M-1$
prefix lengths below it, giving coverage score
\[
S_{\hat{k}_M}+D_{M-1}(\hat{k}_M-1).
\]
We combine this score with the expected progress and latency
penalty in Eq.~\ref{eq:dp}, select the best configuration,
and backtrack to recover its prefix lengths.
With cumulative sums of $S_k$, the joint search requires
$O(BM_{\max})$ time and memory.

\subsection{Alternative Prefix-Selection Policies Ablated}
\label{app:anchor-selection-ablations}

Table~\ref{tab:qwen14-anchor-ablation} compares prefix-selection policies at fixed parallel draft counts
$M\in\{3,5\}$. The policies vary either the
selected prefix lengths or the confidence estimates used by
the dynamic program.

\paragraph{Top-$M$ Confidence.}
Select the draft candidates with the $M$-largest draft probabilities
$d_i$ or micro-verifier confidences $v_i$ and prepare a successor after each selected candidate.
Ties favor earlier positions.

\paragraph{Consecutive Prefix Lengths.}
Predict the longest accepted prefix length $\hat{k}$ whose micro-verifier confidence is at least
$0.5$. Select the $M$ consecutive prefix lengths $\hat{k}-M+1, \hat{k}-M+2, \dots, \hat{k}$.

\paragraph{Uniformly Spaced Prefix Lengths.}
Predict the longest accepted prefix length $\hat{k}$ whose micro-verifier confidence is at least
$0.5$. Select $M$ uniformly spaced prefix lengths $1,\;
1+\left\lfloor\frac{\hat{k}-1}{M-1}\right\rfloor,\;
1+\left\lfloor\frac{2(\hat{k}-1)}{M-1}\right\rfloor,\;
\ldots,\;
\hat{k}$.

\subsection{Fused Attention Mask}
\label{suppl:mask}

We pack verification rows and next-round drafting blocks into
a single attention input. Let $\mathcal C$ denote the cached-prefix
keys, $\mathcal V=\{v_1,\ldots,v_B\}$ the verification rows, and
$\mathcal D_{\hat{k}}=\{d_{\hat{k},1},\ldots,d_{\hat{k},B}\}$
the drafting block associated with selected prefix length
$\hat{k}\in\widehat{\mathcal K}\subseteq\{1,\ldots,B\}$.

With $M=|\widehat{\mathcal K}|$ drafting blocks, the packed input contains $B(M+1)$ query rows. Including the cached prefix, the mask has shape $\mathcal M\in
\{0,1\}^{B(M+1)\times\left(|\mathcal C|+B(M+1)\right)}$ where rows index queries and columns index keys.

For each query row $r$, let $\mathcal A(r)$ denote the keys
it can attend to. For $i\in\{1,\ldots,B\}$, let
\begin{equation}
\begin{aligned}
\mathcal A(v_i)
&= \mathcal C \cup \{v_1,\ldots,v_i\},\\
\mathcal A(d_{\hat{k},i})
&= \mathcal C \cup \{v_j:1\le j\le\hat{k}\}
  \cup \mathcal D_{\hat{k}},\\
\mathcal M_{rs}
&= \mathbb I[s\in\mathcal A(r)].
\end{aligned}
\label{eq:fused_attention_mask}
\end{equation}
Thus, verification rows retain causal attention and cannot
attend to drafting rows. Each drafting block attends to the
cached prefix, its selected proposal prefix, and all rows
within its own block. Within-block attention is bidirectional,
and different drafting blocks remain isolated. We visualize an example attention mask in Fig.~\ref{fig:fused-attention-mask-b3}.

Exhaustive prefix coverage incurs quadratic drafting
cost~\citep{liu2026tidar}. Under our indexing convention,
covering all $B$ possible verified-prefix lengths requires
$B^2$ drafting rows.
\methodname{} instead prepares $MB$ drafting rows from
$M$ selected prefixes, limiting compute and activation
memory devoted to provisional continuations.

\begin{table}[t]
\centering
\small
\setlength{\tabcolsep}{3pt}
\begin{tabular}{@{}lcc@{}}
\toprule
Target model
& \shortstack{Micro-verifier\\latency (ms)}
& \shortstack{Share of\\round latency} \\
\midrule
Qwen3-8B & 0.155 & 2.92--3.75\% \\
Qwen3-14B & 0.153 & 2.21--2.72\% \\
Qwen3.8-27B & 0.153 & 1.45--1.58\% \\
Gemma4-26B-A4B & 0.154 & 2.80--3.18\% \\
\bottomrule
\end{tabular}
\caption{\textbf{Micro-verifier overhead.} Measured CUDA-graph latency of the 4-layer FP8 micro-verifier on a GB200 GPU at concurrency 1. Shares are computed relative to each model's average SPEED-Bench decode round latencies across 1K--32K input lengths.}
\label{tab:micro-verifier-overhead}
\end{table}

\subsection{Selective Next-Round Drafting Ablation}
\label{sec:selective_drafting_ablation}

\begin{figure}[t]
\centering
\includegraphics[width=\columnwidth]{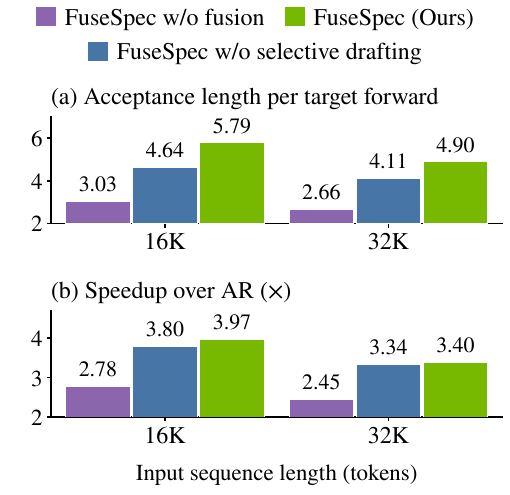}
\caption{\textbf{Ablation of selective drafting on Qwen3-14B.} All methods are train-matched. FuseSpec w/o fusion uses separate drafting and verification passes;
FuseSpec w/o selective drafting retains fusion but prepares a single
fixed-prefix continuation. We report acceptance length and speedups on the SPEED-Bench throughput split with FP8 serving on a GB200 GPU at concurrency~1.}

\label{fig:selective_drafting_ablation}
\end{figure}

We compare FuseSpec with \emph{FuseSpec w/o selective drafting},
which retains fused execution but prepares a single continuation
from a fixed prefix, without signal-guided prefix selection similar to SoloSpec's one-pass
schedule~\citep{molchanov2026solospec}.
FuseSpec instead selects multiple likely accepted prefixes for
next-round drafting.
Fig.~\ref{fig:selective_drafting_ablation} shows that selective
multi-prefix drafting increases acceptance per target forward
by 19--25\% and decoding throughput by 1.6--4.6\%.

\section{Full SPEED-Bench Throughput Results}

Tables~\ref{tab:speedbench-throughput-greedy}
and~\ref{tab:speedbench-throughput-nongreedy} report the full
acceptance-length results on SPEED-Bench's throughput split
under greedy and non-greedy decoding, respectively.
Results are broken down by input context length and entropy
regime across all four target models, including both
off-the-shelf and train-matched drafters.

\begin{table}[t]
\centering
\small
\begin{tabular}{lccc}
\toprule
Draft initialization & 16K & 32K & Avg. \\
\midrule
Mask-only (no self-conditioning) & 4.87 & 4.70 & 4.78 \\
Soft draft-tail carry (FuseSpec) & \textbf{4.95} & \textbf{4.74} & \textbf{4.84} \\
\bottomrule
\end{tabular}
\caption{\textbf{Self-conditioning ablation on Qwen3-8B.} We report tokens per target forward pass ($\tau \uparrow$) on SPEED-Bench input sequence lengths 16K and 32K using fixed $M=5$, greedy decoding, 10K joint updates, BF16 target/LoRA with FP32 auxiliary heads.}
\label{tab:self_conditioning_ablation}
\end{table}

\begin{table*}[t]
\centering
\small
\setlength{\tabcolsep}{4pt}
\renewcommand{\arraystretch}{1.08}
\begin{tabular}{cc*{3}{ccc}}
\toprule
\multicolumn{2}{c}{Micro-verifier} & \multicolumn{3}{c}{16K}
& \multicolumn{3}{c}{32K}
& \multicolumn{3}{c}{Avg.} \\
\cmidrule(lr){1-2}
\cmidrule(lr){3-5}
\cmidrule(lr){6-8}
\cmidrule(lr){9-11}
Layers
& Params
& $\tau$ $\uparrow$
& \shortstack{Acceptance\\acc. (\%) $\uparrow$}
& \shortstack{Full fwd.\\(ms) $\downarrow$}
& $\tau$ $\uparrow$
& \shortstack{Acceptance\\acc. (\%) $\uparrow$}
& \shortstack{Full fwd.\\(ms) $\downarrow$}
& $\tau$ $\uparrow$
& \shortstack{Acceptance\\acc. (\%) $\uparrow$}
& \shortstack{Full fwd.\\(ms) $\downarrow$} \\
\midrule
1 & 1.82M & 4.94 & 90.14\% & 142.80 & 4.71 & 90.46\% & 243.00 & 4.82 & 90.30\% & 193.54 \\
2 & 2.20M & 4.90 & 90.27\% & 143.21 & 4.73 & 90.19\% & 243.60 & 4.81 & 90.23\% & 193.78 \\
4 & 2.95M & \textbf{4.95} & \textbf{91.00\%} & 144.01 & \textbf{4.74} & \textbf{91.12\%} & 244.00 & \textbf{4.84} & \textbf{91.06\%} & 194.54 \\
\bottomrule
\end{tabular}
\caption{\textbf{Micro-verifier depth ablation for Qwen3-8B.}
The micro-verifiers use input features from 2 backbone layers (layers 1, 36) and are trained for 10K updates. Evaluation
uses fixed $M=5$, greedy decoding, and SPEED-Bench input sequence lengths 16K and 32K. Acceptance acc.\ (\%)
reports the fraction of verification rounds in which the verified accepted
prefix length $k^\star$ matches one of the selected candidate prefixes.
Measurements use an H100 with BF16 target/LoRA and FP32 auxiliary heads
under eager execution.}
\label{tab:mv-depth-ablation}
\end{table*}

\begin{table*}[t]
\centering
\small
\setlength{\tabcolsep}{4pt}
\renewcommand{\arraystretch}{1.08}
\begin{tabular}{c*{3}{ccc}}
\toprule
& \multicolumn{3}{c}{16K}
& \multicolumn{3}{c}{32K}
& \multicolumn{3}{c}{Avg.} \\
\cmidrule(lr){2-4}
\cmidrule(lr){5-7}
\cmidrule(lr){8-10}
\# feature taps
& $\tau$ $\uparrow$
& \shortstack{Acceptance\\acc. (\%) $\uparrow$}
& \shortstack{Full fwd.\\(ms) $\downarrow$}
& $\tau$ $\uparrow$
& \shortstack{Acceptance\\acc. (\%) $\uparrow$}
& \shortstack{Full fwd.\\(ms) $\downarrow$}
& $\tau$ $\uparrow$
& \shortstack{Acceptance\\acc. (\%) $\uparrow$}
& \shortstack{Full fwd.\\(ms) $\downarrow$} \\
\midrule
1 & 4.92 & 90.67\% & 143.35 & 4.74 & 90.63\% & 243.42 & 4.83 & 90.65\% & 193.82 \\
2 & \textbf{4.95} & 91.00\% & 144.01 & 4.74 & 91.12\% & 244.00 & 4.84 & 91.06\% & 194.54 \\
4 & \textbf{4.95} & \textbf{91.21\%} & 145.22 & \textbf{4.75} & \textbf{91.30\%} & 245.52 & \textbf{4.85} & \textbf{91.26\%} & 195.90 \\
6 & 4.93 & 91.02\% & 146.49 & 4.74 & 91.23\% & 246.95 & 4.83 & 91.13\% & 197.14 \\
\bottomrule
\end{tabular}
\caption{\textbf{Micro-verifier feature-tap input ablation for Qwen3-8B.}
We fix four micro-verifier layers (2.95M micro-verifier parameters across
all settings). One tap uses the final decoder layer (layer 36); multiple
taps are uniformly spaced between the first and final decoder layers
(2 taps: layers 1, 36; 4 taps: layers 1, 13, 24, 36; 6 taps: layers
1, 8, 15, 22, 29, 36) and combined using learned weighted-sum fusion.
Training, inference, precision, and metric definitions follow
Table~\ref{tab:mv-depth-ablation}.}
\label{tab:mv-taps-fixed-layers4}
\end{table*}

\section{Decoding Latency and Micro-Verifier Overhead}
\label{sec:latency_overhead_addtl_heads}

\begin{figure*}[ht!]
\centering
\includegraphics{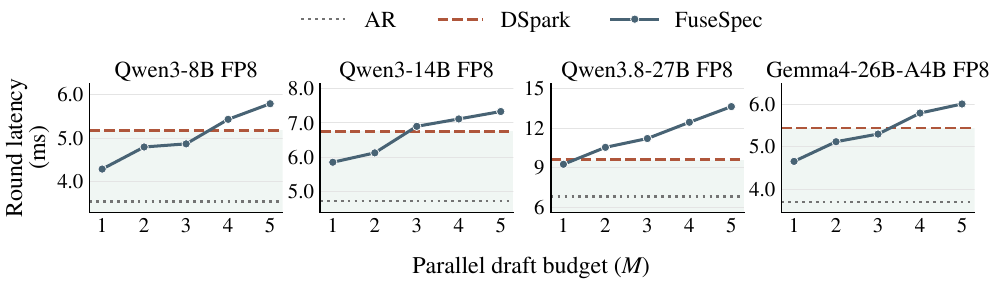}
\caption{\textbf{Round latency versus parallel draft budget.} Profiles use FP8 target backbones (with NVFP4 MoE experts for Gemma4) and 32K context on a GB200 GPU at concurrency 1. AR is one target-model forward; DSpark includes verification and drafting; FuseSpec includes micro-verifier overhead.}
\label{fig:ablation-parallel-drafts-across-m}
\end{figure*}

Figure~\ref{fig:ablation-parallel-drafts-across-m} shows how
decoding-round latency varies with the number of parallel
next-round drafts ($M$) across target models. At 32K context, FuseSpec achieves lower per-round latency than DSpark~\cite{cheng2026dspark} for $M \le 3$ on Qwen3-8B and Gemma4-26B-A4B, $M \le 2$ on Qwen3-14B, and $M = 1$ on the hybrid-recurrent Qwen3.8-27B (9.26 vs.\ 9.61\,ms, exceeding DSpark at $M \ge 2$). DSpark incurs additional latency because its sequential target verification and auxiliary-drafter steps perform separate KV-cache reads each round, whereas FuseSpec amortizes the shared-prefix KV read across verification and parallel drafting in a single forward pass, widening its latency advantage at small $M$.

Table~\ref{tab:micro-verifier-overhead} reports average micro-verifier latencies of 0.15--0.16\,ms, corresponding to 1.45--3.75\% of the SPEED-Bench decode round latencies across 1K--32K input lengths (covering adaptive serving budgets with parallel drafts $M \in \{1,\dots,M_{\max}\}$ with $M_{\max}=5$ for Qwen3-8B, Qwen3-14B, and Gemma4-26B-A4B and $M_{\max}=2$ for Qwen3.8-27B). Micro-verifier latency is constant across draft budgets $M$ and input lengths on a single GB200 GPU at batch size one with FP8 execution (and NVFP4 MoE experts for Gemma4-26B-A4B).

\section{Training Ablations}
\label{suppl:ablations}

\subsection{Draft Self-Conditioning}
\label{suppl:self_conditioning}
We ablate soft draft-tail self-conditioning on Qwen3-8B by comparing
\texttt{[MASK]}-only draft initialization against carrying a detached
top-$64$ draft-distribution embedding mixture into overlapping tail
positions, matched at both training (10K joint updates) and greedy
inference (Table~\ref{tab:self_conditioning_ablation}).
Self-conditioning adds zero parameters and improves pooled mean $\tau$
across SPEED-Bench 16K and 32K from $4.78$ to $4.84$ ($4.87 \to 4.95$ at
16K and $4.70 \to 4.74$ at 32K; macro $\tau$ from $5.10$ to $5.17$),
while reducing decode latency from $40.89$ to $40.19$\,ms/tok. This
confirms that reusing prior-round draft predictions provides a
meaningful warm start for iterative refinement.

\subsection{Micro-Verifier Depth}
\label{suppl:microverifier_depth}
Increasing micro-verifier depth from one to four layers improves acceptance accuracy (the fraction of rounds where $k^\star \in \hat{\mathcal{K}}_\pi$) by 0.76 percentage points on average
(90.30\% to 91.06\%; +0.86\,pp at 16K and +0.66\,pp at 32K) and raises
mean acceptance length $\tau$ from 4.82 to 4.84
(Table~\ref{tab:mv-depth-ablation}), whereas a two-layer model shows
no consistent gain over one layer (90.23\% accuracy, $\tau = 4.81$).
Moving from one to four layers adds only 1.13M parameters
(1.82M to 2.95M) and 1.00\,ms (+0.5\%) in eager full-forward latency,
motivating our four-layer default.

\subsection{Micro-Verifier Feature Taps}
\label{suppl:microverifier_taps}

Feature taps provide hidden states from selected backbone
layers to inform the micro-verifier's predictions. We combine these states
at each draft position $j$ using a weighted sum:
\begin{align}
\tilde{h}_j
=
h_j^{(L)}
+
\sum_{\ell \in \mathcal{T}\setminus\{L\}}
a_\ell\,\mathrm{LayerNorm}\!\left(h_j^{(\ell)}\right),
\end{align}
where $\mathcal{T}$ contains the selected layers, including
the final layer $L$. The learned scalar weights $a_\ell$
are initialized to zero, so the fused representation initially equals the final-layer state. Our main configuration
uses the first and final layers.

We concatenate $\tilde{h}_j$ with the candidate token embedding
and project the result into the micro-verifier's hidden space.
Its causal Transformer processes these representations together
with verified-context features to predict token-level acceptance
probabilities. Weighted fusion preserves the input dimension
of the projection as the number of taps increases.

Table~\ref{tab:mv-taps-fixed-layers4} evaluates how the number of feature taps influences downstream performance, micro-verifier prediction accuracy, and forward-pass latency.

\begin{table*}[t]
\centering
\small
\caption{
\textbf{Average acceptance length $\tau$ per target-backbone decode
forward on the SPEED-Bench throughput split: greedy decoding.}
H, M, and L denote high-, mixed-, and low-entropy categories.
\methodname{} uses latency-aware prefix selection with an adaptive
parallel draft count $M\in\{1,\ldots,5\}$ for Qwen3-8B,
Qwen3-14B, and Gemma4-26B-A4B, and $M\in\{1,2\}$ for Qwen3.8-27B.
Targets and drafters use BF16.
}
\label{tab:speedbench-throughput-greedy}
\begin{adjustbox}{max width=\textwidth}
\begin{speedbenchtabular}
\multicolumn{22}{l}{\textbf{Qwen3-8B}} \\
\multicolumn{22}{l}{\textit{Off-the-shelf drafters}} \\
DFlash & 2.81 & 4.51 & 4.31 & 3.87 & 2.89 & 4.57 & 4.73 & 4.07 & 2.63 & 4.48 & 2.22 & 3.11 & 2.21 & 3.45 & 1.77 & 2.48 & 1.72 & 2.11 & 1.57 & 1.80 & 3.07 \\
DSpark & \textbf{3.17} & 4.48 & 4.44 & 4.03 & 3.21 & 4.55 & 4.66 & 4.14 & 3.28 & 4.90 & 2.68 & 3.62 & 3.12 & 4.88 & 2.22 & 3.41 & 2.78 & 4.35 & 2.14 & 3.09 & 3.66 \\
\multicolumn{22}{l}{\textit{Train-matched drafters}} \\
EAGLE-3 & 2.70 & 4.14 & 3.57 & 3.47 & 2.80 & 4.28 & 3.86 & 3.65 & 3.03 & 4.91 & 2.58 & 3.51 & 3.00 & 5.19 & 2.19 & 3.46 & 2.86 & 4.49 & 2.28 & 3.21 & 3.46 \\
DFlash & 2.60 & 3.96 & 3.45 & 3.33 & 2.66 & 4.05 & 3.74 & 3.48 & 2.92 & 4.82 & 2.63 & 3.46 & 2.84 & 4.82 & 2.18 & 3.28 & 2.56 & 4.02 & 2.11 & 2.90 & 3.29 \\
DSpark & 2.70 & 4.36 & 3.71 & 3.59 & 2.78 & 4.46 & 4.06 & 3.77 & 3.07 & 5.26 & 2.83 & 3.72 & 2.99 & 5.26 & 2.23 & 3.49 & 2.78 & 4.65 & 2.17 & 3.20 & 3.55 \\
FuseSpec & 3.15 & \textbf{4.94} & \textbf{5.17} & \textbf{4.42} & \textbf{3.35} & \textbf{5.20} & \textbf{5.81} & \textbf{4.78} & \textbf{3.83} & \textbf{6.24} & \textbf{7.03} & \textbf{5.70} & \textbf{3.85} & \textbf{6.39} & \textbf{6.80} & \textbf{5.68} & \textbf{3.72} & \textbf{5.53} & \textbf{5.87} & \textbf{5.04} & \textbf{5.13} \\
\midrule
\multicolumn{22}{l}{\textbf{Qwen3-14B}} \\
\multicolumn{22}{l}{\textit{Off-the-shelf drafters}} \\
DFlash & 2.52 & 3.89 & 4.01 & 3.47 & 2.57 & 4.04 & 4.18 & 3.60 & 2.71 & 4.67 & 3.06 & 3.48 & 2.93 & 4.75 & 2.60 & 3.42 & 2.70 & 4.30 & 2.73 & 3.24 & 3.44 \\
DSpark & \textbf{2.74} & 4.36 & 4.42 & 3.84 & 2.82 & 4.53 & 4.70 & 4.01 & 2.90 & 5.09 & 3.16 & 3.72 & 3.18 & 5.19 & 2.65 & 3.68 & \textbf{3.00} & 4.86 & 2.88 & 3.58 & 3.77 \\
\multicolumn{22}{l}{\textit{Train-matched drafters}} \\
EAGLE-3 & 2.24 & 3.98 & 3.38 & 3.20 & 2.34 & 4.23 & 3.61 & 3.39 & 2.55 & 5.12 & 2.63 & 3.43 & 2.80 & 5.32 & 2.33 & 3.48 & 2.64 & 4.79 & 2.55 & 3.33 & 3.37 \\
DFlash & 2.20 & 3.82 & 3.40 & 3.14 & 2.27 & 4.03 & 3.66 & 3.32 & 2.42 & 4.78 & 2.83 & 3.34 & 2.61 & 4.73 & 2.41 & 3.25 & 2.31 & 3.99 & 2.54 & 2.95 & 3.20 \\
DSpark & 2.29 & 4.18 & 3.67 & 3.38 & 2.37 & 4.40 & 3.97 & 3.58 & 2.54 & 5.23 & 3.03 & 3.60 & 2.75 & 5.30 & 2.44 & 3.50 & 2.49 & 4.73 & 2.48 & 3.24 & 3.46 \\
FuseSpec & 2.72 & \textbf{4.98} & \textbf{5.28} & \textbf{4.33} & \textbf{2.84} & \textbf{5.25} & \textbf{5.88} & \textbf{4.66} & \textbf{3.26} & \textbf{6.32} & \textbf{6.12} & \textbf{5.23} & \textbf{3.64} & \textbf{6.70} & \textbf{6.72} & \textbf{5.69} & 2.98 & \textbf{5.05} & \textbf{5.40} & \textbf{4.48} & \textbf{4.88} \\
\midrule
\multicolumn{22}{l}{\textbf{Qwen3.8-27B}} \\
\multicolumn{22}{l}{\textit{Off-the-shelf drafters}} \\
DFlash2 & \textbf{2.77} & 4.57 & 5.30 & 4.21 & \textbf{2.80} & 4.61 & 5.53 & 4.31 & \textbf{2.80} & 4.83 & 4.22 & 3.95 & \textbf{2.80} & 5.04 & 4.07 & 3.97 & \textbf{2.78} & 4.87 & 4.45 & 4.03 & 4.10 \\
DSpark & 2.60 & 4.07 & 5.06 & 3.91 & 2.61 & 4.13 & 5.29 & 4.01 & 2.61 & 4.39 & 4.17 & 3.72 & 2.64 & 4.66 & 4.05 & 3.78 & 2.62 & 4.39 & 4.40 & 3.80 & 3.85 \\
\multicolumn{22}{l}{\textit{Train-matched drafters}} \\
EAGLE-3 & 2.25 & 3.96 & 4.24 & 3.48 & 2.27 & 3.92 & 4.60 & 3.60 & 2.21 & 4.09 & 3.85 & 3.38 & 2.19 & 4.25 & 3.25 & 3.23 & 2.14 & 3.95 & 3.30 & 3.13 & 3.36 \\
DFlash & 2.21 & 3.86 & 4.21 & 3.43 & 2.23 & 3.84 & 4.60 & 3.56 & 2.21 & 4.17 & 4.51 & 3.63 & 2.22 & 4.42 & 3.81 & 3.48 & 2.19 & 4.10 & 3.57 & 3.28 & 3.48 \\
DSpark & 2.29 & 4.24 & 4.67 & 3.73 & 2.31 & 4.21 & 5.16 & 3.89 & 2.29 & 4.58 & 5.08 & 3.98 & 2.30 & 4.82 & 4.13 & 3.75 & 2.25 & 4.54 & 3.73 & 3.51 & 3.77 \\
FuseSpec & 2.58 & \textbf{4.60} & \textbf{6.03} & \textbf{4.41} & 2.60 & \textbf{4.67} & \textbf{6.82} & \textbf{4.70} & 2.66 & \textbf{5.12} & \textbf{8.25} & \textbf{5.34} & 2.71 & \textbf{5.59} & \textbf{8.91} & \textbf{5.73} & 2.73 & \textbf{5.25} & \textbf{8.43} & \textbf{5.47} & \textbf{5.13} \\

\midrule
\multicolumn{22}{l}{\textbf{Gemma4-26B-A4B}} \\
\multicolumn{22}{l}{\textit{Off-the-shelf drafters}} \\
DFlash & 1.93 & 3.51 & 4.54 & 3.33 & 1.98 & 3.61 & 4.63 & 3.41 & 1.74 & 3.91 & 3.65 & 3.10 & 1.76 & 4.24 & 3.31 & 3.11 & 1.82 & 4.05 & 3.29 & 3.05 & 3.20 \\
DSpark & 2.15 & 3.64 & 4.58 & 3.46 & 2.20 & 3.73 & 4.69 & 3.54 & 1.91 & 3.93 & 3.38 & 3.07 & 1.92 & 4.13 & 2.51 & 2.86 & 1.95 & 3.97 & 2.67 & 2.87 & 3.16 \\
\multicolumn{22}{l}{\textit{Train-matched drafters}} \\
EAGLE-3 & 1.90 & 3.37 & 3.66 & 2.98 & 1.90 & 3.44 & 3.48 & 2.94 & 1.61 & 3.02 & 2.10 & 2.25 & 1.52 & 2.76 & 1.86 & 2.04 & 1.45 & 2.35 & 1.98 & 1.92 & 2.43 \\
DFlash & 1.89 & 3.32 & 3.66 & 2.96 & 1.92 & 3.36 & 3.48 & 2.92 & 1.71 & 3.57 & 2.34 & 2.54 & 1.71 & 3.71 & 2.10 & 2.50 & 1.75 & 3.69 & 2.44 & 2.63 & 2.71 \\
DSpark & 1.92 & 3.56 & 3.92 & 3.13 & 1.93 & 3.61 & 3.64 & 3.06 & 1.72 & 3.73 & 2.23 & 2.56 & 1.74 & 3.91 & 2.06 & 2.57 & 1.77 & 4.01 & 2.45 & 2.74 & 2.81 \\
FuseSpec & \textbf{2.51} & \textbf{4.51} & \textbf{5.98} & \textbf{4.33} & \textbf{2.60} & \textbf{4.65} & \textbf{6.55} & \textbf{4.60} & \textbf{2.24} & \textbf{5.08} & \textbf{7.85} & \textbf{5.06} & \textbf{2.06} & \textbf{4.79} & \textbf{7.17} & \textbf{4.67} & \textbf{2.10} & \textbf{4.60} & \textbf{7.67} & \textbf{4.79} & \textbf{4.69} \\
\end{speedbenchtabular}
\end{adjustbox}
\end{table*}

\begin{table*}[t]
\centering
\small
\caption{
\textbf{Average acceptance length $\tau$ per target-backbone decode
forward on the SPEED-Bench throughput split: non-greedy decoding.}
We use $T=0.7$ for Qwen and $T=1$ for Gemma.
H, M, and L denote high-, mixed-, and low-entropy categories.
\methodname{} uses latency-aware prefix selection with an adaptive
parallel draft count $M\in\{1,\ldots,5\}$ for Qwen3-8B,
Qwen3-14B, and Gemma4-26B-A4B, and $M\in\{1,2\}$ for Qwen3.8-27B.
Targets and drafters use BF16.
}
\label{tab:speedbench-throughput-nongreedy}
\begin{adjustbox}{max width=\textwidth}
\begin{speedbenchtabular}
\multicolumn{22}{l}{\textbf{Qwen3-8B}} \\ 
\multicolumn{22}{l}{\textit{Off-the-shelf drafters}} \\
DFlash & 2.45 & 3.89 & 4.04 & 3.46 & 2.40 & 4.02 & 4.39 & 3.60 & 2.24 & 3.86 & 2.13 & 2.74 & 1.92 & 2.98 & 1.68 & 2.20 & 1.52 & 1.81 & 1.49 & 1.61 & 2.72 \\ 
DSpark & 2.91 & 4.29 & 4.39 & 3.87 & 2.94 & 4.37 & 4.53 & 3.95 & 2.93 & 4.67 & 2.68 & 3.42 & 2.91 & 4.73 & 2.14 & 3.26 & 2.51 & 4.14 & 2.09 & 2.91 & 3.48 \\ 
\multicolumn{22}{l}{\textit{Train-matched drafters}} \\
EAGLE-3 & 2.45 & 3.90 & 3.34 & 3.23 & 2.44 & 3.98 & 3.65 & 3.36 & 2.66 & 4.61 & 2.51 & 3.26 & 2.65 & 4.95 & 2.12 & 3.24 & 2.51 & 4.19 & 2.20 & 2.96 & 3.21 \\
DFlash & 2.37 & 3.73 & 3.38 & 3.16 & 2.34 & 3.82 & 3.68 & 3.28 & 2.56 & 4.51 & 2.56 & 3.21 & 2.53 & 4.57 & 2.14 & 3.08 & 2.24 & 3.72 & 2.06 & 2.67 & 3.08 \\
DSpark & 2.44 & 4.15 & 3.73 & 3.44 & 2.50 & 4.32 & 4.05 & 3.62 & 2.68 & 5.01 & 2.81 & 3.50 & 2.70 & 5.11 & 2.28 & 3.36 & 2.53 & 4.38 & 2.13 & 3.01 & 3.39 \\
FuseSpec & \textbf{3.01} & \textbf{4.84} & \textbf{5.16} & \textbf{4.34} & \textbf{2.99} & \textbf{4.94} & \textbf{5.74} & \textbf{4.56} & \textbf{3.45} & \textbf{6.02} & \textbf{7.08} & \textbf{5.51} & \textbf{3.61} & \textbf{6.19} & \textbf{6.75} & \textbf{5.52} & \textbf{3.56} & \textbf{5.39} & \textbf{6.07} & \textbf{5.01} & \textbf{4.99} \\
\midrule
\multicolumn{22}{l}{\textbf{Qwen3-14B}} \\
\multicolumn{22}{l}{\textit{Off-the-shelf drafters}} \\
DFlash & 2.28 & 3.65 & 3.95 & 3.29 & 2.31 & 3.77 & 4.02 & 3.37 & 2.35 & 4.40 & 2.92 & 3.22 & 2.51 & 4.50 & 2.54 & 3.18 & 2.36 & 4.01 & 2.61 & 2.99 & 3.21 \\
DSpark & 2.52 & 4.15 & 4.40 & 3.69 & 2.56 & 4.29 & 4.65 & 3.83 & 2.57 & 4.92 & 3.16 & 3.55 & 2.85 & 5.04 & 2.56 & 3.48 & 2.71 & 4.68 & 2.84 & 3.41 & 3.59 \\
\multicolumn{22}{l}{\textit{Train-matched drafters}} \\
EAGLE-3 & 2.06 & 3.84 & 3.31 & 3.07 & 2.14 & 4.03 & 3.51 & 3.23 & 2.24 & 4.88 & 2.56 & 3.22 & 2.44 & 5.09 & 2.28 & 3.27 & 2.41 & 4.59 & 2.44 & 3.15 & 3.19 \\
DFlash & 2.04 & 3.60 & 3.40 & 3.01 & 2.05 & 3.73 & 3.58 & 3.12 & 2.12 & 4.50 & 2.73 & 3.12 & 2.30 & 4.48 & 2.39 & 3.06 & 2.08 & 3.70 & 2.46 & 2.75 & 3.01 \\
DSpark & 2.11 & 4.07 & 3.61 & 3.26 & 2.17 & 4.15 & 3.98 & 3.43 & 2.29 & 5.02 & 3.03 & 3.45 & 2.44 & 5.10 & 2.45 & 3.33 & 2.26 & 4.58 & 2.47 & 3.10 & 3.32 \\
FuseSpec & \textbf{2.57} & \textbf{4.67} & \textbf{5.17} & \textbf{4.14} & \textbf{2.60} & \textbf{5.04} & \textbf{5.86} & \textbf{4.50} & \textbf{2.90} & \textbf{6.03} & \textbf{6.23} & \textbf{5.05} & \textbf{3.22} & \textbf{6.42} & \textbf{6.58} & \textbf{5.41} & \textbf{2.81} & \textbf{5.19} & \textbf{5.38} & \textbf{4.46} & \textbf{4.71} \\
\midrule
\multicolumn{22}{l}{\textbf{Qwen3.8-27B}} \\
\multicolumn{22}{l}{\textit{Off-the-shelf drafters}} \\
DFlash2 & \textbf{2.67} & 4.42 & 5.14 & 4.08 & 2.64 & 4.40 & 5.23 & 4.09 & 2.60 & 4.68 & 4.16 & 3.81 & 2.65 & 4.89 & 4.04 & 3.86 & 2.64 & 4.74 & 4.31 & 3.90 & 3.95 \\
DSpark & 2.48 & 3.93 & 4.90 & 3.77 & 2.45 & 3.96 & 5.14 & 3.85 & 2.44 & 4.25 & 4.05 & 3.58 & 2.46 & 4.50 & 3.96 & 3.64 & 2.46 & 4.27 & 4.30 & 3.68 & 3.70 \\
\multicolumn{22}{l}{\textit{Train-matched drafters}} \\
EAGLE-3 & 2.13 & 3.84 & 4.14 & 3.37 & 2.15 & 3.77 & 4.24 & 3.39 & 2.07 & 3.96 & 3.68 & 3.24 & 2.07 & 4.11 & 3.16 & 3.11 & 2.02 & 3.81 & 3.16 & 3.00 & 3.22 \\
DFlash & 2.10 & 3.68 & 3.99 & 3.26 & 2.11 & 3.65 & 4.39 & 3.38 & 2.08 & 4.01 & 4.35 & 3.48 & 2.11 & 4.23 & 3.70 & 3.35 & 2.06 & 3.92 & 3.42 & 3.14 & 3.32 \\
DSpark & 2.21 & 4.17 & 4.56 & 3.65 & 2.21 & 4.11 & 4.95 & 3.76 & 2.17 & 4.46 & 4.89 & 3.84 & 2.18 & 4.70 & 4.10 & 3.66 & 2.16 & 4.46 & 3.62 & 3.41 & 3.66 \\
FuseSpec & 2.64 & \textbf{4.74} & \textbf{6.08} & \textbf{4.48} & \textbf{2.66} & \textbf{4.74} & \textbf{6.46} & \textbf{4.62} & \textbf{2.66} & \textbf{5.20} & \textbf{8.08} & \textbf{5.31} & \textbf{2.68} & \textbf{5.59} & \textbf{8.78} & \textbf{5.68} & \textbf{2.71} & \textbf{5.27} & \textbf{8.25} & \textbf{5.41} & \textbf{5.10} \\
\midrule
\multicolumn{22}{l}{\textbf{Gemma4-26B-A4B}} \\
\multicolumn{22}{l}{\textit{Off-the-shelf drafters}} \\
DFlash & 1.70 & 2.97 & 3.91 & 2.86 & 1.75 & 3.01 & 4.00 & 2.92 & 1.54 & 3.31 & 3.16 & 2.67 & 1.56 & 3.53 & 2.86 & 2.65 & 1.59 & 3.41 & 2.88 & 2.63 & 2.74 \\
DSpark & 2.09 & 3.51 & 4.43 & 3.34 & 2.13 & 3.60 & 4.56 & 3.43 & 1.86 & 3.77 & 3.25 & 2.96 & 1.87 & 3.93 & 2.38 & 2.73 & 1.89 & 3.77 & 2.58 & 2.75 & 3.04 \\
\multicolumn{22}{l}{\textit{Train-matched drafters}} \\
EAGLE-3 & 1.73 & 3.02 & 3.23 & 2.66 & 1.72 & 3.03 & 3.01 & 2.59 & 1.47 & 2.68 & 1.91 & 2.02 & 1.40 & 2.46 & 1.69 & 1.85 & 1.36 & 2.13 & 1.81 & 1.76 & 2.18 \\
DFlash & 1.73 & 2.93 & 3.30 & 2.65 & 1.75 & 2.95 & 3.14 & 2.61 & 1.58 & 3.11 & 2.14 & 2.28 & 1.58 & 3.22 & 1.90 & 2.23 & 1.61 & 3.19 & 2.22 & 2.34 & 2.42 \\
DSpark & 1.88 & 3.41 & 3.78 & 3.03 & 1.89 & 3.42 & 3.47 & 2.93 & 1.68 & 3.55 & 2.13 & 2.45 & 1.69 & 3.64 & 1.92 & 2.42 & 1.73 & 3.82 & 2.29 & 2.61 & 2.69 \\
FuseSpec & \textbf{2.46} & \textbf{4.32} & \textbf{5.84} & \textbf{4.21} & \textbf{2.56} & \textbf{4.38} & \textbf{6.27} & \textbf{4.41} & \textbf{2.22} & \textbf{4.77} & \textbf{7.41} & \textbf{4.80} & \textbf{2.17} & \textbf{4.72} & \textbf{7.09} & \textbf{4.66} & \textbf{2.18} & \textbf{4.53} & \textbf{7.34} & \textbf{4.68} & \textbf{4.55} \\
\end{speedbenchtabular}
\end{adjustbox}
\end{table*}

\end{document}